\documentclass[runningheads]{llncs}

\usepackage{eccv}

\usepackage{eccvabbrv}

\usepackage{subcaption}
\usepackage{multirow}
\usepackage{xcolor}
\usepackage{tabularx}
\newcolumntype{C}{>{\centering\arraybackslash}X}
\usepackage{graphicx}
\usepackage{booktabs}

\usepackage[accsupp]{axessibility}  %

\usepackage{algorithm} 
\usepackage{algpseudocode}
\usepackage{setspace}

\usepackage{caption}
\makeatletter
\begingroup

  \let\floatstyle\relax
\endgroup
\usepackage{float}

\def\fs@ruled{%
  \def\@fs@cfont{\bfseries}\let\@fs@capt\floatc@ruled
  \def\@fs@pre{\hrule height.8pt depth0pt \kern2pt}%
  \def\@fs@post{\kern2pt\hrule height.8pt depth0pt \relax}%
  \def\@fs@mid{\kern2pt\hrule height.8pt depth0pt \kern2pt}%
  \let\@fs@iftopcapt\iftrue}

\floatstyle{ruled}
\restylefloat{algorithm}
\makeatother

\algrenewcommand\algorithmicrequire{\textbf{Require:}}
\algrenewcommand\algorithmicensure{\textbf{Output:}}

\algrenewcommand\algorithmiccomment[1]{\hfill\(\triangleright\)~\textit{\textcolor{gray!70!black}{#1}}}
\newcommand{\AlgComment}[1]{\Comment{#1}}

\algrenewcommand\algorithmicrequire{\textbf{Input:}}
\algrenewcommand\algorithmicensure{\textbf{Output:}}

\usepackage{caption}
\usepackage{hyperref}

\usepackage{orcidlink}

\begin{document}

\title{SegESR: Segmentation Enhanced Super-Resolution via Structurally Guided Diffusion} 

\author{Andrea Tomasoni\inst{1}\orcidlink{0009-0007-7736-6501} \and
Romeo Lanzino\inst{2}\orcidlink{0000-0003-2939-3007} \and
Marco Raoul Marini\inst{1}\orcidlink{0000-0002-2540-2570} \and
Omar Bayoumi\inst{1}\orcidlink{0009-0005-8315-1246} \and
Luigi Cinque\inst{1}\orcidlink{0000-0001-9149-2175} \and
Elisa Ricci\inst{3}\orcidlink{0000-0002-0228-1147}}

\authorrunning{A.~Tomasoni et al.}

\institute{Sapienza University of Rome, Rome, Italy\\
\email{\{tomasoni,marini,bayoumi,cinque\}@di.uniroma1.it} \and
KTH Royal Institute of Technology, Stockholm, Sweden\\
\email{lanzino@kth.se} \and
University of Trento, Trento, Italy\\
\email{e.ricci@unitn.it}}

\maketitle

\begin{abstract}

Diffusion-based Image Super-Resolution (ISR) models achieve remarkable perceptual quality but often suffer from structural hallucinations. Specifically, existing semantic-aware methods rely on high-level tags or text prompts that inherently lack fine-grained geometric information. In this work, we propose \textit{Segmentation Enhanced Super-Resolution} (SegESR), a framework leveraging the hierarchical layout-preserving features of a foundational segmentation model, alongside text, to construct a robust structural scaffold for the restoration process. To effectively integrate these priors, we introduce the \textit{Parallel Attention Fusion Block} (PAFB), which disentangles semantic and spatial conditions, injecting them via a parallel stream architecture. Furthermore, we design a perceptual loss optimized directly within the pre-trained segmentation feature space. Extensive experiments demonstrate that SegESR effectively mitigates hallucinations, substantially improving synthetic fidelity ($+2.22$ dB PSNR, $+0.06$ SSIM) and providing competitive real-world perceptual quality.

\end{abstract}

\begin{figure}[t!]
    \centering
    \setlength{\tabcolsep}{1.5pt}
    {
    \scriptsize
    \begin{tabular}{@{} cc|cccc @{}}
        
        \includegraphics[width=0.16\textwidth]{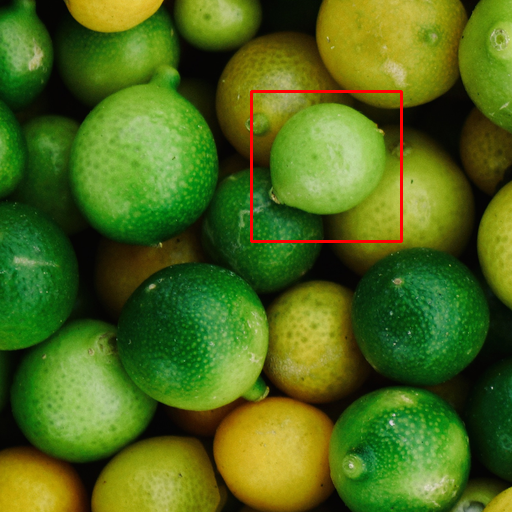} &
        \includegraphics[width=0.16\textwidth]{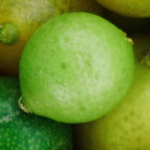} &
        \includegraphics[width=0.16\textwidth]{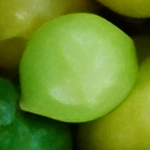} &
        \includegraphics[width=0.16\textwidth]{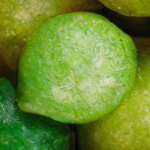} &
        \includegraphics[width=0.16\textwidth]{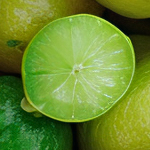} &
        \includegraphics[width=0.16\textwidth]{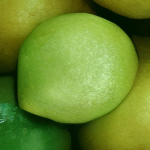} \\
        
        \includegraphics[width=0.16\textwidth]{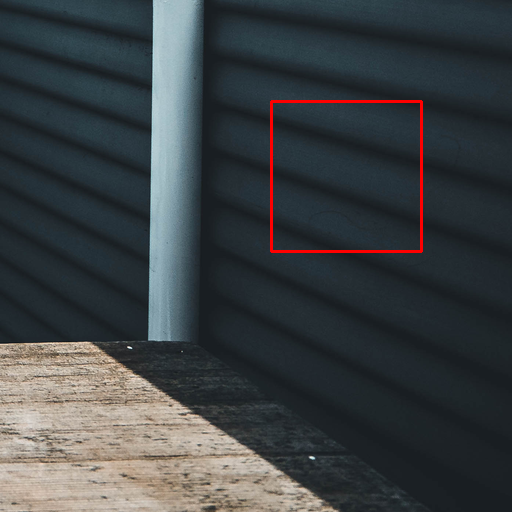} &
        \includegraphics[width=0.16\textwidth]{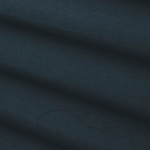} &
        \includegraphics[width=0.16\textwidth]{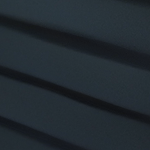} &
        \includegraphics[width=0.16\textwidth]{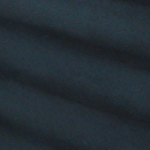} &
        \includegraphics[width=0.16\textwidth]{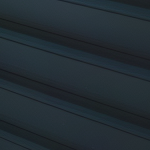} &
        \includegraphics[width=0.16\textwidth]{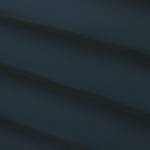} \\
        
        \includegraphics[width=0.16\textwidth]{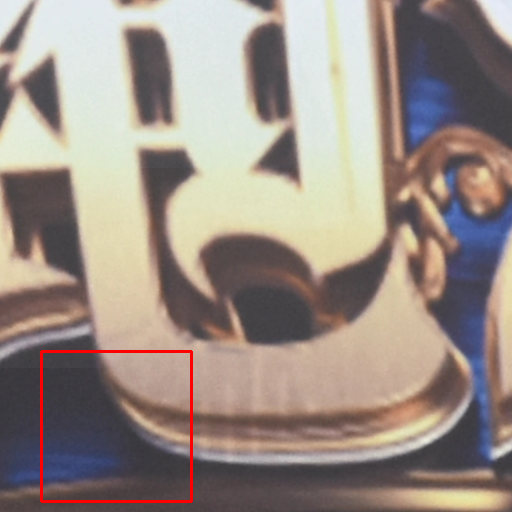} &
        \includegraphics[width=0.16\textwidth]{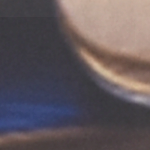} &
        \includegraphics[width=0.16\textwidth]{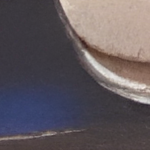} &
        \includegraphics[width=0.16\textwidth]{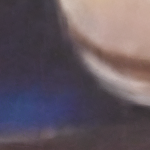} &
        \includegraphics[width=0.16\textwidth]{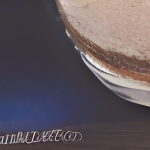} &
        \includegraphics[width=0.16\textwidth]{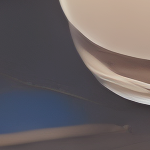} \\

        \includegraphics[width=0.16\textwidth]{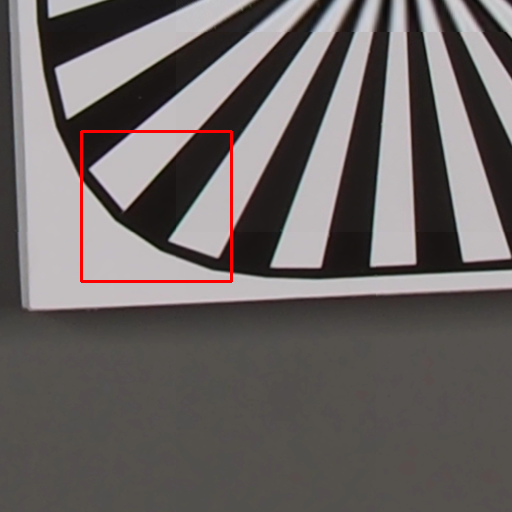} &
        \includegraphics[width=0.16\textwidth]{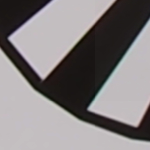} &
        \includegraphics[width=0.16\textwidth]{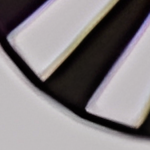} &
        \includegraphics[width=0.16\textwidth]{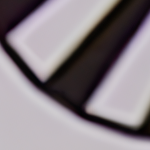} &
        \includegraphics[width=0.16\textwidth]{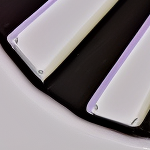} &
        \includegraphics[width=0.16\textwidth]{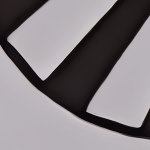} \\

        GT & 
        GT &
        Real-ESRGAN & 
        LDM & 
        SeeSR & 
        \textbf{SegESR} \\[0.3ex]
        
        with ROI & 
        &
        \cite{wang2021real} & 
        \cite{rombach2022high}
        & \cite{wu2024seesr}
        & \textbf{(ours)}
        \\
        
    \end{tabular}
    }
    \caption{Visual showcase of SegESR against state-of-the-art ISR methods. While generative baselines tend to introduce artifacts or hallucinate over-sharpened details, our model synthesizes more faithful, realistic textures strictly aligned with the Ground Truth (GT). Best viewed zoomed in.}
    \label{fig:showcase}
\end{figure}

\section{Introduction}
\label{sec:introduction}

The pursuit of high-fidelity visual restoration remains a central focus in computer vision, particularly in Image Super-Resolution (ISR), where the goal is to recover a high-resolution (HR) image from a low-resolution (LR) counterpart. Traditional optimization strategies, relying on convolutional~\cite{dong2015image,lim2017enhanced,wang2020deep} or Transformer-based~\cite{liang2021swinir,chen2023activating,chen2023dual} architectures, typically struggle to synthesize realistic textures~\cite{ledig2017photo, wang2018esrgan}. To achieve more natural image generation, the field increasingly adopted Diffusion Models (DMs)~\cite{ho2020denoising} and Latent DMs (LDMs)~\cite{rombach2022high}; by iteratively sampling from a learned data distribution, these models bypass the limitations of deterministic direct mapping to render highly detailed, perceptually superior results even under severe degradations~\cite{saharia2022image,wang2024exploiting}.

Despite the advantages, safely guiding the generative power of LDMs remains an open problem~\cite{luo2025taming}. Indeed, without rigorous constraints, diffusion priors naturally tend to fabricate visually plausible but incoherent features~\cite{aithal2024understanding,zhang2023adding}. Existing strategies aim to mitigate such behavior by conditioning the network on different types of information, such as textual descriptions or categorical maps~\cite{wu2024seesr,qu2024xpsr,xiao2024semantic,tsao2024holisdip}. However, these mechanisms are often inadequately tailored to the stringent demands of ISR, lacking edge-awareness or degrading significantly for real-world inputs~\cite{yang2024pixel}. Building on the previous observation, we ask whether a foundation model can serve as a stronger anchor than those classification-pretrained backbones the field has converged on~\cite{goldblum2023battle,zhang2025deep,wei2024stronger}, and what the cost of that substitution is along the perception-distortion axis.

In ISR tasks, the accurate delineation of object boundaries and spatial relationships is just as crucial as texture synthesis. To address this, we present \textit{Segmentation Enhanced Super-Resolution}, SegESR, a novel framework that injects the robust spatial awareness of a foundation model for semantic segmentation into the LDM pipeline, alongside text. In particular, we propose a carefully designed architecture to integrate these distinct signals, and develop a concurrent processing mechanism that treats geometric and semantic priors as parallel (rather than competing) signals, balancing generation quality with boundary adherence, as shown in \cref{fig:showcase}. Unlike existing methodologies~\cite{wang2025enhanced}, we optimize within the feature manifold by means of a dedicated perceptual loss, and target the stricter structural-coherence regime of generalized restoration.
Our primary contributions are summarized as follows:

\begin{itemize}
    \item We introduce SegESR, a novel ISR framework that harnesses rich representations from a state-of-the-art foundational segmentation model and semantic priors as conditioning for the LDM.

\item We design PAFB, a parallel injection module to mitigate signal dilution in concurrent streams, explicitly disentangling semantic and structural cues to prevent feature interference.

\item We propose a perceptual loss function that optimizes within a pre-trained segmentation feature space, improving geometric fidelity over standard losses.

\item Extensive experiments and an in-depth ablation study on synthetic and real-world benchmarks show that SegESR achieves competitive results compared to the state-of-the-art.
\end{itemize}

\section{Related Work}
\label{sec:related_works}

\textbf{Generative ISR.} Early deep learning approaches primarily focus on minimizing pixel-wise reconstruction errors. Convolutional Neural Networks (CNNs)~\cite{dong2015image,dong2014learning,kim2016accurate,lim2017enhanced,zhang2018image,haris2018deep,zhang2018residual,dai2019second} and Vision Transformers (ViTs)~\cite{liang2021swinir,chen2023activating,chen2023dual,lu2022transformer,conde2022swin2sr} established the baseline for this paradigm, yet consistently producing over-smoothed results by suppressing high-frequency textures in favor of mean-squared error optimization. To overcome such a perceptual ceiling, Generative Adversarial Networks (GANs)~\cite{ledig2017photo,wang2018esrgan,zhang2021designing,wang2021real,zhang2019ranksrgan,liang2022details} shifted the objective from fidelity to realism. However, while achieving more natural perceived images, they frequently hallucinate intricate details that are entirely absent in the LR inputs. In addition, GAN-based training remains notoriously difficult to stabilize, often suffering from mode collapse~\cite{metz2016unrolled,Arjovsky2017WassersteinG,srivastava2017veegan}. Recently, DMs~\cite{ho2020denoising,dhariwal2021diffusion} have emerged as a robust alternative, offering superior stability and distributional coverage. While methods like SR3~\cite{saharia2022image} operate in the pixel space, the field has largely shifted towards LDMs~\cite{rombach2022high,yue2023resshift,wang2024sinsr}, which perform the diffusion process in a compressed latent space rather than the high-dimensional pixel domain, thereby significantly reducing computational overhead. To effectively steer this powerful but unconstrained generation, state-of-the-art approaches such as StableSR~\cite{wang2024exploiting} and DiffBIR~\cite{lin2024diffbir} leverage time-aware encoders and ControlNet~\cite{zhang2023adding} adapters. The need for precise control motivates the recent exploration of different types of conditioning. 

\textbf{Semantic and Structural Conditioning.} To constrain the generative process, research has pivoted toward semantic-aware guidance, through the employment of Text-to-Image (T2I) DMs~\cite{zhang2023adding,li2023gligen}. In particular, SeeSR~\cite{wu2024seesr} proposes mitigating semantic ambiguity by leveraging both hard tags and soft prompts from the degraded input, thereby directing the DM to preserve fidelity. Alongside this, PASD~\cite{yang2024pixel} and XPSR~\cite{qu2024xpsr} follow a similar philosophy, relying on textual descriptions or captions to modulate the results. While effective, several studies highlight the limitations of such cues; knowing \textit{what} an image contains does not inform the model \textit{where} its boundaries lie~\cite{zhang2023adding,li2023gligen}. Consequently, explicit structural guidance has been actively explored~\cite{nazeri2019edgeconnect,tsao2024holisdip,xiao2024semantic}. Approaches like HoliSDiP~\cite{tsao2024holisdip} and SegSR~\cite{xiao2024semantic} integrate discrete maps to align synthesized textures with object categories, but fail to provide dense structural guidance. Most closely related to our work, Wang \etal~\cite{wang2025enhanced} inject the Segment Anything Model 2 (SAM 2)~\cite{ravi2024sam2} backbone encoder embeddings into the diffusion pipeline, but omit the dense mask logits which encode fine-grained boundary information. Furthermore, their focus is primarily on User-Generated Content (UGC), overlooking the strict structural coherence required for generalized restoration tasks.

\textbf{Conditioning Methods.} Injecting heterogeneous information into DMs has motivated several architectural designs. IP-Adapter \cite{ye2023ip} proposes decoupled cross-attention that processes text and image prompts through separate attention paths before sequential aggregation. Conversely, Uni-ControlNet~\cite{zhao2023uni} consolidates diverse local and global signals within a single ControlNet, sharing parameters across diverse input types. While these works establish that multi-modal conditioning benefits from decoupling, they process conditions in an order that allocates priority to one modality at a time.

\textbf{Perceptual Optimization.} Standard perceptual losses~\cite{johnson2016perceptual,ledig2017photo,zhang2018unreasonable,wang2018esrgan} rely on classification backbones (\eg, VGG~\cite{simonyan2014very}) that inherently prioritize semantic abstraction over spatial fidelity. This invariance allows models to generate realistic textures that are nonetheless spatially misaligned with the input~\cite{rad2019srobb}. While edge-based losses have been proposed~\cite{seif2018edge,fang2020soft,yang2017deep}, they lack semantic understanding. SAM~\cite{kirillov2023segment}, and its successor SAM 2~\cite{ravi2024sam2}, revolutionized image segmentation by enabling promptable, zero-shot generalization. Crucially, its Hiera encoder~\cite{ryali2023hiera} is explicitly designed to preserve dense spatial layouts for mask prediction, making it a superior candidate for structural supervision.

\section{Method}
\label{sec:method}

The current paradigm for guided ISR heavily relies on classification-based vision-language models~\cite{radford2021learning,yang2024pixel}. By design, these backbones enforce spatial invariance through pooling, sacrificing fine-grained geometric localization to achieve robust high-level semantic understanding. While this equips the generative process with strong priors, the lack of dense spatial constraints often leads to structural hallucinations during reverse diffusion. Recognizing such a bottleneck, our work shifts the conditioning framework toward dense prediction. Rather than relying solely on textual cues, we harness the hierarchically rich, layout-preserving representations of a foundational segmentation model. This shift from invariant to dense spatial priors supplies the DM with a robust structural scaffold, ensuring the synthesized output remains geometrically faithful to the degraded input.

\begin{figure}[t!]
    \centering
    \includegraphics[width=\textwidth]{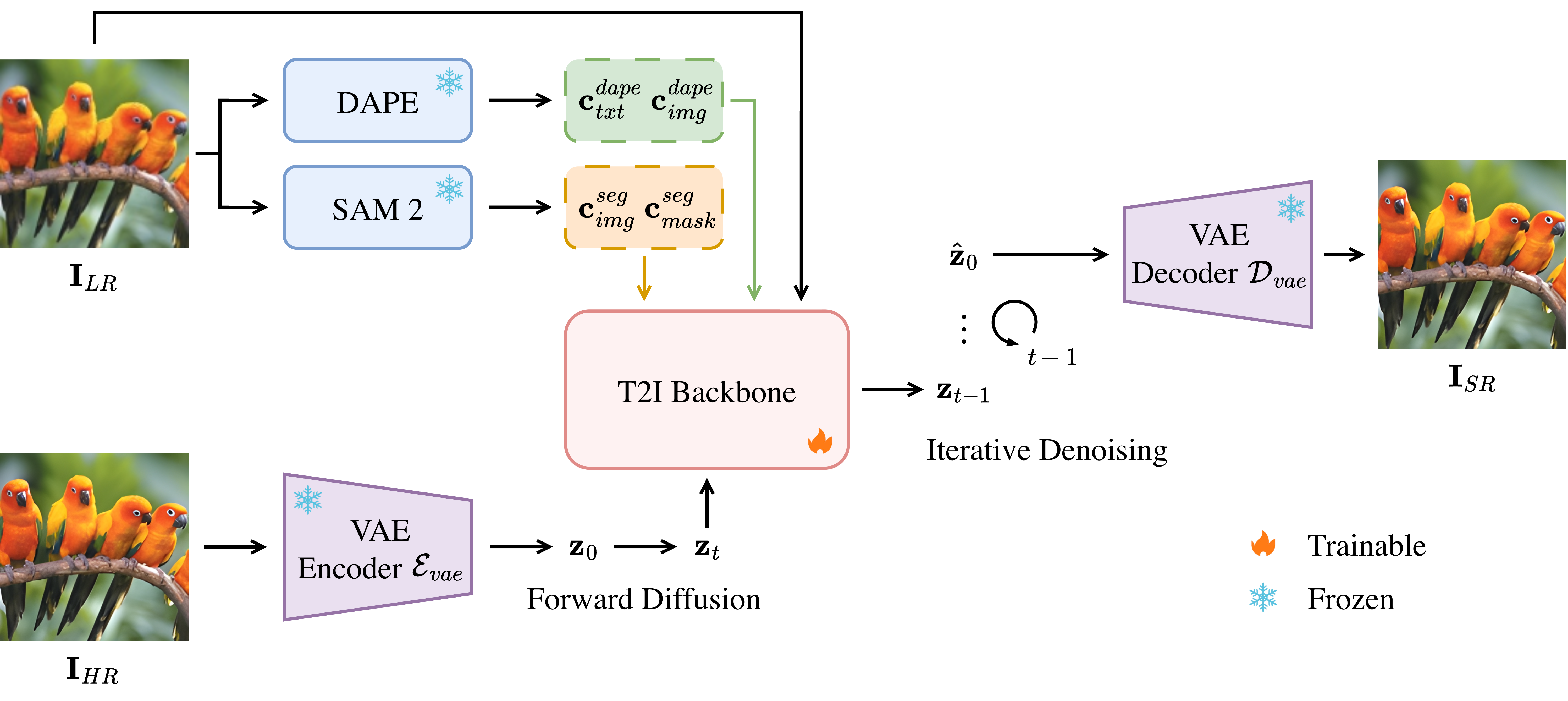}
    \caption{Overview of the proposed SegESR framework. From an LR input, $\mathbf{I}_{LR}$, frozen DAPE and SAM 2 encoders extract priors $\{\mathbf{c}^{dape}_{txt}, \mathbf{c}^{dape}_{img}, \mathbf{c}^{seg}_{img}, \mathbf{c}^{seg}_{mask}\}$ to guide the T2I backbone's reverse diffusion, yielding the super-resolved output $\mathbf{I}_{SR}$.}
    \label{fig:model_overview}
\end{figure}

Our proposed architecture, SegESR, illustrated in \cref{fig:model_overview}, builds upon the SeeSR T2I diffusion framework~\cite{wu2024seesr}, anchoring the generative process with robust dense spatial priors. Formally, given an LR input $\mathbf{I}_{LR} \in \mathbb{R}^{H \times W \times 3}$, the goal is to reconstruct the HR counterpart $\mathbf{I}_{HR} \in \mathbb{R}^{sH \times sW \times 3}$, with $s$ being the scaling factor. The synthesis is performed within the compressed space of a frozen VAE~\cite{rombach2022high}, defined by an encoder $\mathcal{E}_{vae}$ and a decoder $\mathcal{D}_{vae}$. The diffusion process operates on the latent representation $\mathbf{z}_{0} = \mathcal{E}_{vae}(\mathbf{I}_{HR})$. During training, Gaussian noise $\boldsymbol{\epsilon} \sim \mathcal{N}(\mathbf{0}, \mathbf{I})$ is added to $\mathbf{z}_{0}$ to produce a noisy latent $\mathbf{z}_{t}$ at timestep $t$. Conversely, when denoising, a U-Net~\cite{ronneberger2015u} $\epsilon_{\theta}$ iteratively removes noise to estimate the clean latent $\hat{\mathbf{z}}_{0}$, which is subsequently passed through $\mathcal{D}_{vae}$ to yield the final reconstructed image $\mathbf{I}_{SR} = \mathcal{D}_{vae}(\hat{\mathbf{z}}_{0})$.

\begin{figure}[t!]
    \centering
        \begin{subfigure}[t]{0.45\textwidth}
            \centering
            \includegraphics[width=\textwidth]{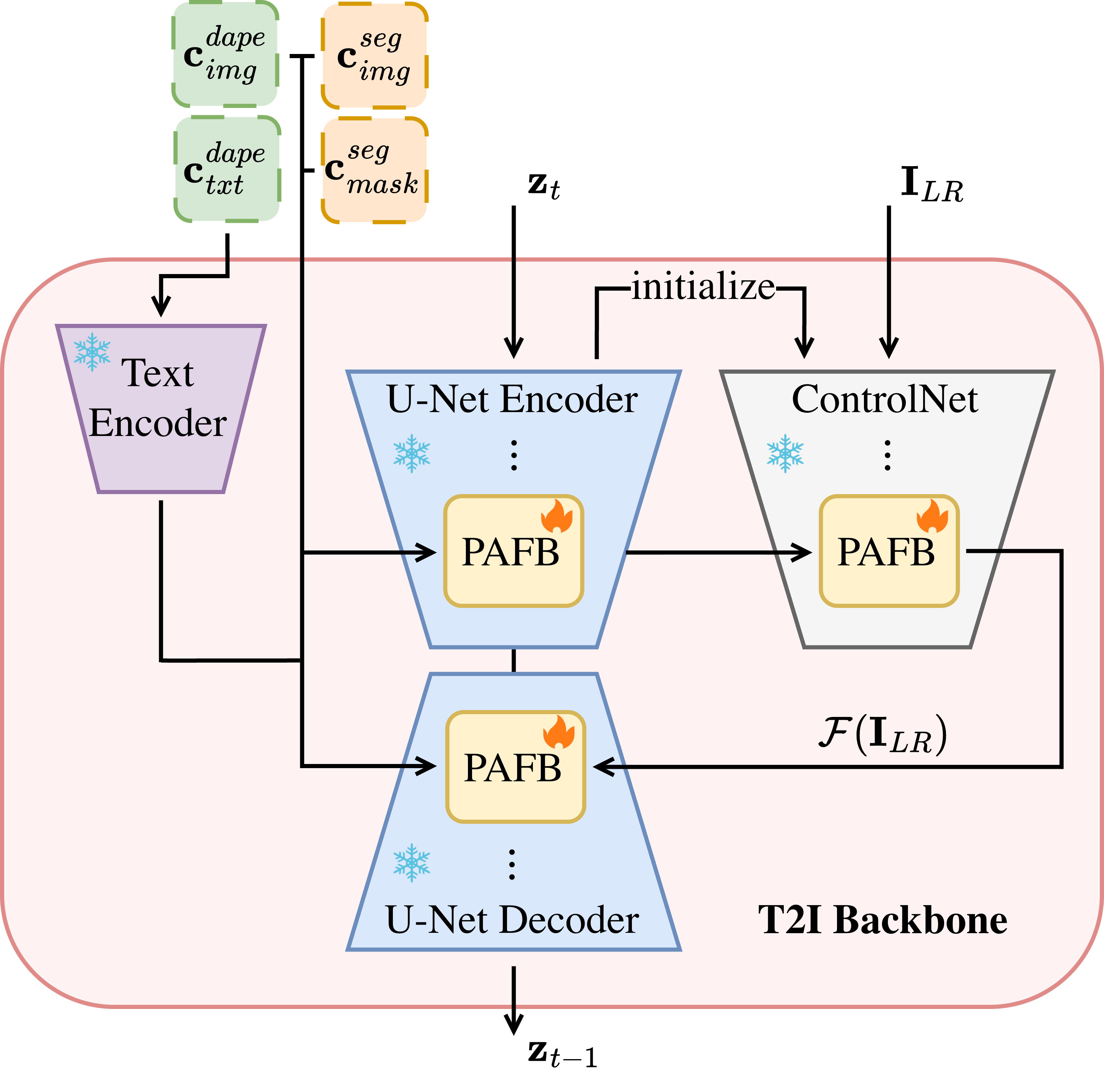}
            \caption{Trainable PAFB modules are embedded within the frozen U-Net and ControlNet, facilitating the mapping of the noisy latent $\mathbf{z}_t$ to a guided, cleaner representation $\mathbf{z}_{t-1}$.}
            \label{fig:dm}
        \end{subfigure}%
    \hfill
    \begin{subfigure}[t]{0.48\textwidth}
        \centering
        \includegraphics[width=\textwidth]{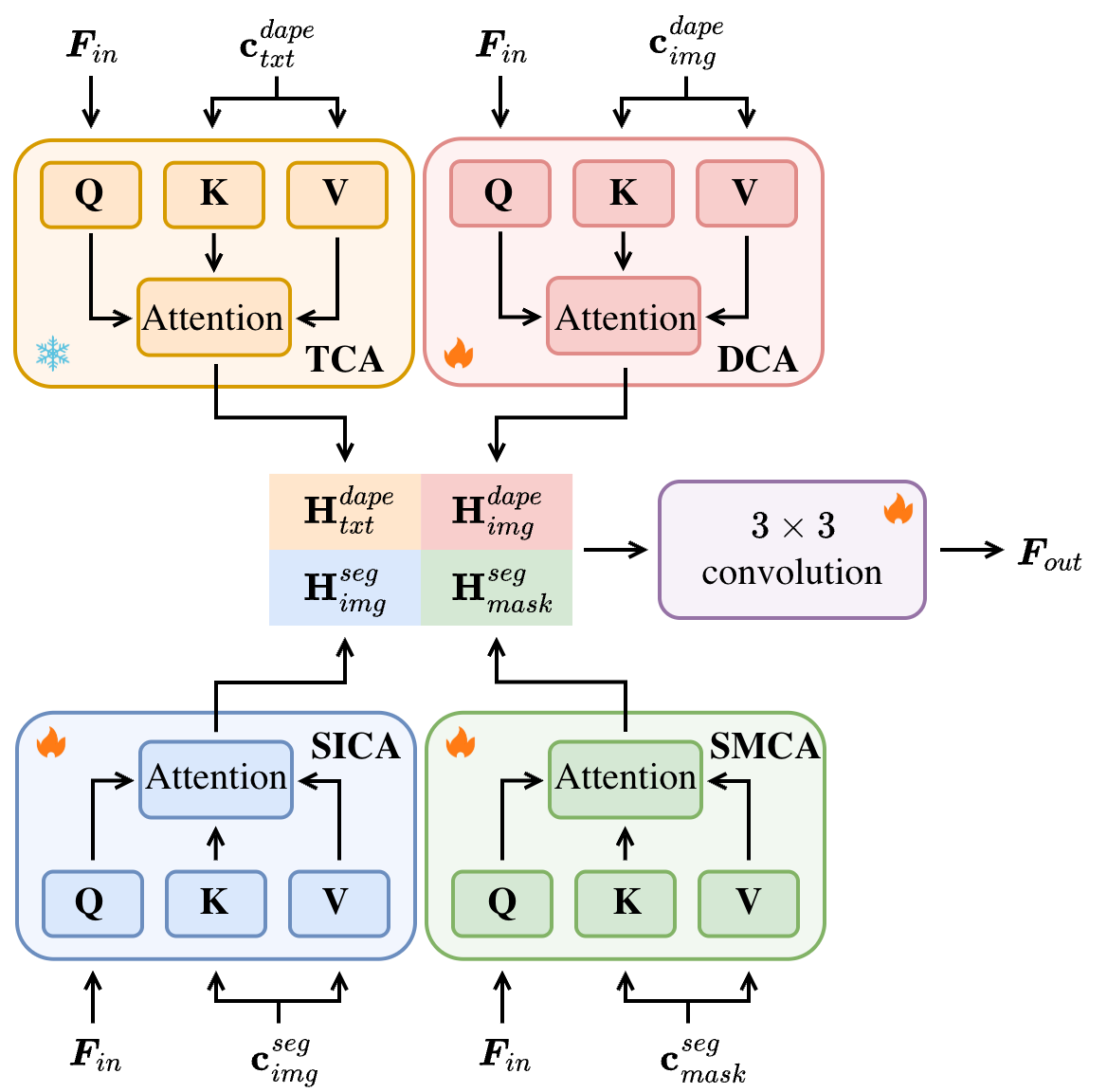}
        \caption{Parallel Attention Fusion Block (PAFB). Spatial features $\mathbf{F}_{in}$ query the multi-modal priors across four parallel attention branches. The resulting representations ($\mathbf{H}$) are concatenated and adaptively fused via a $3 \times 3$ convolution to yield the unified output $\mathbf{F}_{out}$.}
        \label{fig:pafb}
    \end{subfigure}
    \caption{\textbf{(a)} The pre-trained T2I backbone is equipped with PAFB modules to guide the restoration process. \textbf{(b)} Inside PAFB, diverse multi-modal conditioning are processed in parallel to yield a unified feature representation.}
    \label{}
\end{figure}

Without compromising the pre-trained generative model, we freeze the SeeSR weights and achieve spatial control by injecting our novel, trainable \textit{Parallel Attention Fusion Block} (PAFB) into the ControlNet and U-Net components of the T2I backbone (\cref{fig:dm}). To prevent strong semantic signals from diluting fine-grained geometric constraints, PAFB queries multi-modal priors across parallel attention branches and adaptively fuses them via a convolutional operation to yield a unified representation. As a consequence, the denoising trajectory is conditioned on a heterogeneous set $\mathcal{C} = \{ \mathbf{c}^{dape}_{txt}, \mathbf{c}^{dape}_{img}, \mathbf{c}^{seg}_{img}, \mathbf{c}^{seg}_{mask}\}$ derived from two distinct streams:

\begin{itemize}
    \item \textbf{Semantic Stream.} We utilize the Degradation-Aware Prompt Extractor (DAPE) module of SeeSR~\cite{wu2024seesr} to derive text tags $\mathbf{c}^{dape}_{txt}$ to enhance the network's perception, and image embeddings $\mathbf{c}^{dape}_{img}$ to provide additional representation information. Together, they guide the high-frequency texture synthesis.

    \item \textbf{Structural Stream.} We leverage a state-of-the-art segmentation model, SAM 2~\cite{ravi2024sam2}, to extract global image embeddings $\mathbf{c}^{seg}_{img}$ and dense, probability mask logits $\mathbf{c}^{seg}_{mask}$. These priors enforce spatial consistency, ensuring that the final output faithfully respects the underlying geometric composition of the original input.
\end{itemize}

Optimization is performed using the following diffusion objective~\cite{rombach2022high}:

\begin{equation}
\mathcal{L}_{d} = \mathbb{E}_{\mathbf{z}_0, \boldsymbol{\epsilon}, t, \mathcal{C}, \mathbf{I}_{LR}} \left[ \| \boldsymbol{\epsilon} - \epsilon_\theta(\mathbf{z}_t, t, \mathcal{C}, \mathcal{F}(\mathbf{I}_{LR})) \|_2^2 \right],
\label{eq:diffusion_loss}
\end{equation}

where $\mathbf{z}_t$ represents the noisy latent at timestep $t$, $\boldsymbol{\epsilon}$ is the added GT noise, $\mathcal{C}$ is the conditioning set defined above, and $\mathcal{F}(\mathbf{I}_{LR})$ denotes the features extracted from the ControlNet. 

The remainder of this section details our approach: we first explain the extraction process of the structural guidance in \cref{sub:structural_guidance}, then we present the architectural details of PAFB and the parallel fusion strategy in \cref{sub:PAFB}, and finally we describe the complete training objective in \cref{sub:training_objectives}.

\subsection{Structural Prior Extraction}
\label{sub:structural_guidance}

The structural conditioning stream leverages the frozen SAM 2 backbone to derive two distinct representations from $\mathbf{I}_{LR}$: global image embeddings and dense mask logits.

\textbf{Global Image Embeddings.} The Hiera image encoder, $\mathcal{E}_{sam}$, constructs a hierarchical representation of the input that preserves the spatial layout~\cite{ryali2023hiera}. To establish our global structural prior, we isolate and retain the feature maps directly from the encoder's final stage:

\begin{equation}
    \mathbf{c}^{seg}_{img} = \mathcal{E}_{sam}^{(L)}(\mathbf{I}_{LR}) \in \mathbb{R}^{\frac{H}{32} \times \frac{W}{32} \times C},
    \label{eq:sam2_image_embeddings}
\end{equation}

where $L$ denotes the final layer, $C$ represents the embedding dimension, $H$ and $W$ are the height and width of the LR image, respectively, and the $\frac{1}{32}$ scale corresponds to the maximum spatial downsampling of the encoder. This formulation provides the DM with a structural scaffold that maintains geometric integrity while respecting object separation.

\textbf{Mask Logits.} To resolve complex high-frequency boundaries that exceed the granularity of the encoder representation, we exploit the mask decoder $\mathcal{D}_{mask}$. Unlike standard approaches that condition on binary masks $\mathbf{M} \in \{ 0,1 \}^{H \times W}$~\cite{park2019semantic,wang2018recovering}, we harness the raw continuous outputs: we prompt the model using a point grid $\mathcal{P}$, filtering the resulting candidates by stability score $\alpha > \tau$. For each valid prompt $p \in \mathcal{P}$, $\mathcal{D}_{mask}(\mathbf{c}^{seg}_{img}, p)$ returns multiple logits. We isolate the optimal one by matching its score to the initially predicted Intersection over Union (IoU). Retaining the top $N$ candidates sorted by area yields a stacked representation $\mathbf{L} \in \mathbb{R}^{N \times 256 \times 256}$. The final soft mask conditioning is obtained via bilinear upsampling and pixel-wise maximum aggregation:

\begin{equation}
    \mathbf{c}^{seg}_{mask} = \max_{n \in {1, \dots, N}} \left( \mathcal{B}(\mathbf{L}_n) \right) \in \mathbb{R}^{H \times W},
    \label{eq:sam2_mask_logits}
\end{equation}

where $\mathbf{L}_n$ represents the $n$-th extracted logit, $N$ the number of candidates, $\mathcal{B}(\cdot)$ the upsampling operation, and $H \times W$ the target resolution. The maximum operator is chosen over softer aggregation alternatives (\eg, mean or softmax-weighted averaging) to preserve the highest-confidence boundary prediction at each pixel~\cite{stergiou2021refining,qiu2018global,nguyen2022topological}. The resulting map forms a continuous spatial probability prior, enabling SegESR to strictly enforce edges in well-defined regions while retaining the flexibility to hallucinate realistic textures in areas with structural ambiguity.

\subsection{PAFB Architecture}
\label{sub:PAFB}

Conventional multi-modal T2I DMs typically adopt a serial injection paradigm for priors (\eg, $text \rightarrow image \rightarrow depth$)~\cite{zhang2023adding,saharia2022photorealistic,huang2023composer}. We hypothesize, and confirm through both existing literature~\cite{li2025longdiff,hajian2025madn} and our own empirical evidence, that such a sequential design induces information attenuation, diluting the conditioning strength of earlier signals. To tackle this problem, we propose PAFB, which implements a parallelized injection mechanism directly within the cross-attention blocks of ControlNet and U-Net of our method.

Illustrated in \cref{fig:pafb}, the intermediate spatial feature map, $\mathbf{F}_{in}$, serves as the query for four concurrent attention branches: \textit{Text Cross-Attention} (TCA); \textit{DAPE Cross-Attention} (DCA); \textit{SAM Image Cross-Attention} (SICA); and \textit{SAM Mask Cross-Attention} (SMCA). These ingest the conditioning $\mathbf{c}^{dape}_{txt}$, $\mathbf{c}^{dape}_{img}$, $\mathbf{c}^{seg}_{img}$ and $\mathbf{c}^{seg}_{mask}$ respectively. Formally, for each conditioning $\mathbf{c} \in \mathcal{C}$, we compute the specific response, $\mathbf{H}_{\mathbf{c}}$, as:

\begin{equation}
    \mathbf{H}_{\mathbf{c}} = \text{Attention}(\mathbf{F}_{in}\mathbf{W}_{Q,\mathbf{c}}, \mathbf{c}\mathbf{W}_{K,\mathbf{c}}, \mathbf{c}\mathbf{W}_{V,\mathbf{c}}),
    \label{eq:parallel_attn}
\end{equation}

where $\mathbf{W}_{Q,\mathbf{c}}$, $\mathbf{W}_{K,\mathbf{c}}$, and $\mathbf{W}_{V,\mathbf{c}}$ denote the learnable projection matrices. This yields a set of spatially aligned feature maps, $\{ \mathbf{H}^{dape}_{txt}, \mathbf{H}^{dape}_{img}, \mathbf{H}^{seg}_{img}, \mathbf{H}^{seg}_{mask} \}$, that are concatenated along the channel dimension and aggregated into a single unified representation, $\mathbf{F}_{out}$, through a learned fusion operator:

\begin{equation}
    \mathbf{F}_{out} = \phi_{fuse} \left( [\mathbf{H}^{dape}_{txt} ; \mathbf{H}^{dape}_{img} ; \mathbf{H}^{seg}_{img} ; \mathbf{H}^{seg}_{mask}] \right).
\label{eq:fusion}
\end{equation}

Here, $\phi_{fuse}(\cdot)$ is a $3 \times 3$ convolution parametrized by weights $\mathbf{W}_{fuse} \in \mathbb{R}^{C \times 4C \times 3 \times 3}$ that allows SegESR to modulate the importance of each prior, balancing semantic texture generation with structural constraint, conditioned on the local context.

\subsection{Training Objectives}
\label{sub:training_objectives}

The network is optimized via a composite objective that balances high-frequency fidelity with structural semantic plausibility. While \cref{eq:diffusion_loss} governs the probabilistic trajectory, it operates solely in the compressed latent space, often failing to penalize hallucinations in the pixel domain. To enforce strict geometric consistency, we introduce a perceptual objective that minimizes discrepancies directly within the spatially preserving feature space of SAM 2.

Since SegESR predicts noise rather than the image itself, we bridge the latent-pixel gap by approximating the posterior mean $\hat{\mathbf{z}}_{0}$ from the current noisy state $\mathbf{z}_{t}$, using the DDPM reparameterization~\cite{ho2020denoising}:

\begin{equation}
    \hat{\mathbf{z}}_0 = \frac{1}{\sqrt{\bar{\alpha}_t}}\left( \mathbf{z}_t - \sqrt{1 - \bar{\alpha}_t} \cdot \epsilon_{\theta}(\mathbf{z}_t, t, \mathcal{C}, \mathcal{F}(\mathbf{I}_{LR})) \right),
    \label{eq:z0_approx}
\end{equation}

where $\bar{\alpha}_t$ follows the noise schedule defined in~\cite{ho2020denoising}. The approximated image $\hat{\mathbf{I}}_{0} = \mathcal{D}_{vae}(\hat{\mathbf{z}}_{0})$ is then projected into the manifold of the frozen SAM 2 encoder, $\mathcal{E}_{sam}$. We compute the structural loss as the $\ell_2$ distance between the reconstructed and GT features:

\begin{equation}
    \mathcal{L}_{sam} = \left\lVert \mathcal{E}_{sam}(\hat{\mathbf{I}}_{0}) - \mathcal{E}_{sam}(\mathbf{I}_{HR}) \right\rVert_2^2.
\label{eq:sam2_loss}
\end{equation}

Finally, the overall training objective is defined as:

\begin{equation}
    \mathcal{L} = \mathcal{L}_{d} + \lambda \cdot \mathcal{L}_{sam},
\label{eq:final_loss}
\end{equation}

with $\lambda$ governing the trade-off between noise prediction accuracy and perceptual structural alignment.

\section{Experiments}
\label{sec:experiments}

\subsection{Experimental Setup}
\label{sub:experimental_setup}

\textbf{Datasets.} Following~\cite{wu2024seesr}, we train SegESR on a composite dataset, merging  LSDIR~\cite{li2023lsdir} and FFHQ~\cite{karras2019style}. LSDIR is an extensive collection containing highly diverse subjects, featuring nature, animals, and urban landscapes. FFHQ, on the other hand, provides a set of $70K$ faces at a resolution of $1024 \times 1024$. We use a 15$\%$ random subset for the former and the first $5K$ images for the latter. The LR samples are generated from the Real-ESRGAN degradation method~\cite{wang2021real}. During evaluation, we assess performance on synthetic data using the DIV2K-Val test set~\cite{wu2024seesr}, while for the real-world domain we test robustness against unseen, in-the-wild artifacts on RealSR~\cite{cai2019toward}.\footnote{Please refer to \cref{sup:appendix} for further benchmarks.}

\textbf{Metrics.} To provide a comprehensive analysis of reconstruction quality, we quantify pixel-level recovery via Peak Signal-to-Noise Ratio (PSNR) and Structural Similarity Index Measure (SSIM). Because these often misalign with human perception~\cite{blau2018perception}, we incorporate DISTS~\cite{ding2020image} to accurately estimate the preservation of details. Additionally, to evaluate unconstrained scenarios lacking GT, we employ the state-of-the-art no-reference metrics MUSIQ~\cite{ke2021musiq} and CLIPIQA~\cite{wang2023exploring}.

\textbf{Baselines.} We conduct a rigorous comparison against representative state-of-the-art approaches. We include Real-ESRGAN~\cite{wang2021real} and BSRGAN~\cite{zhang2021designing} as the established standards for adversarial training, and LDM~\cite{rombach2022high}, StableSR~\cite{wang2024exploiting}, ResShift~\cite{yue2023resshift}, DiffBIR~\cite{lin2024diffbir}, PASD~\cite{yang2024pixel}, and SeeSR~\cite{wu2024seesr} as diffusion-based methods.

\textbf{Implementation Details.} SegESR is built upon Stable Diffusion (SD) 2-base~\cite{rombach2022high}, with weights initialized from SeeSR~\cite{wu2024seesr} and SAM 2~\cite{ravi2024sam2}. We strictly adhere to the baseline $\times 4$ super-resolution protocol ($s = 4$, $128 \times 128 \rightarrow 512 \times 512$). Training is conducted on a single NVIDIA RTX 4090 using BF16 mixed precision, and AdamW quantized at 8 bits as optimizer~\cite{dettmers20218}. To simulate the large-batch training of the baseline while operating under single-GPU memory constraints, we use a batch size of 1 with 4 gradient accumulation steps. The optimization follows a two-stage strategy: first, we align the newly introduced parallel branches for $20K$ steps ($lr = 9.0 \times 10^{-7}$); subsequently, we perform joint fine-tuning for $28K$ iterations using differential learning rates ($2.0 \times 10^{-7}$ for the pre-trained layers, $5.0 \times 10^{-7}$ for new modules). During inference, we adopt the spaced DDPM sampling~\cite{nichol2021improved} with 50 timesteps, a Classifier-Free Guidance (CFG)~\cite{ho2022classifier} value of $5.5$, set the perceptual loss weight $\lambda$ of \cref{eq:final_loss} to $0.1$, $\tau$ to $0.9$ and $N$ of \cref{eq:sam2_mask_logits} to 150.

\begin{table}[t!]
    \centering
    \caption{Quantitative comparison between our model SegESR and state-of-the-art GAN~\cite{wang2021real,zhang2021designing} and diffusion-based~\cite{rombach2022high,wang2024exploiting,yue2023resshift,lin2024diffbir,yang2024pixel,wu2024seesr} ISR methods (divided by architecture) across DIV2K-Val and RealSR. \textbf{Best}, \underline{second-best}, and \textit{third-best} results are highlighted.}
    \resizebox{\textwidth}{!}{%
    \setlength{\tabcolsep}{3pt}
        \begin{tabular}{l|c|ccccc|ccccc}
        \toprule
        \multicolumn{1}{l|}{\rule{0pt}{3ex}\raisebox{-2ex}[0pt][0pt]{\textbf{Method}}} & \raisebox{-2ex}[0pt][0pt]{\textbf{Architecture}} & \multicolumn{5}{c|}{\textbf{DIV2K-Val}} & \multicolumn{5}{c}{\textbf{RealSR}} \\[1ex] 
        & & PSNR $\uparrow$ & SSIM $\uparrow$ & DISTS $\downarrow$ & MUSIQ $\uparrow$ & CLIPIQA $\uparrow$ & PSNR $\uparrow$ & SSIM $\uparrow$ & DISTS $\downarrow$ & MUSIQ $\uparrow$ & CLIPIQA $\uparrow$ \\[1ex] \midrule
        \rule{0pt}{3ex}BSRGAN\mbox{~\cite{zhang2021designing}} & \multirow{2}{*}{\hfil \raisebox{-0.8ex}[0pt][0pt]{GAN-based}\hfil} & \textit{21.87} & \textit{0.5539} & 0.2737 & 59.11 & 0.5183 & \textbf{26.39} & \textbf{0.7654} & \underline{0.2121} & 63.21 & 0.5001 \\[1ex] 
        Real-ESRGAN\mbox{~\cite{wang2021real}} & & \underline{21.94} & \underline{0.5736} & 0.2601 & 58.64 & 0.5424 & \textit{25.69} & \underline{0.7616} & \textbf{0.2063} & 60.18 & 0.4449 \\[1ex] \midrule
        \rule{0pt}{3ex}LDM\mbox{~\cite{rombach2022high}} & \multirow{7}{*}{\hfil \raisebox{-3ex}[0pt][0pt]{Diffusion-based}\hfil} & 21.26 & 0.5239 & 0.2500 & 56.52 & 0.5695 & 25.48 & 0.7148 & 0.2213 & 58.81 & 0.5709 \\[1ex] 
        StableSR\mbox{~\cite{wang2024exploiting}} & & 20.84 & 0.4887 & 0.2542 & 62.95 & 0.6486 & 24.70 & 0.7085 & \textit{0.2135} & \textit{65.78} & 0.6178 \\[1ex]
        ResShift\mbox{~\cite{yue2023resshift}} & & 21.75 & 0.5422 & 0.2606 & 58.23 & 0.5948 & \underline{26.31} & \textit{0.7421} & 0.2498 & 58.43 & 0.5444 \\[1ex] 
        DiffBIR\mbox{~\cite{lin2024diffbir}} & & 20.94 & 0.4938 & \textit{0.2471} & 65.23 & \textit{0.6664} & 24.77 & 0.6572 & 0.2310 & 64.85 & 0.6386 \\[1ex] 
        PASD\mbox{~\cite{yang2024pixel}} & & 20.77 & 0.4958 & 0.2538 & \textit{66.85} & \underline{0.6799} & 24.29 & 0.6630 & 0.2259 & \underline{68.69} & \textit{0.6590} \\[1ex]
        SeeSR\mbox{~\cite{wu2024seesr}} & & 21.19 & 0.5386 & \textbf{0.2257} & \textbf{68.33} & \textbf{0.6946} & 25.18 & 0.7216 & 0.2223 & \textbf{69.77} & \underline{0.6612} \\[1ex]
        \textbf{SegESR (ours)} & & \textbf{23.41} & \textbf{0.6012} & \underline{0.2438} & \underline{67.35} & 0.6596 & 24.01 & 0.6837 & 0.2668 & \underline{68.69} & \textbf{0.6695} \\[1ex] \bottomrule
        \end{tabular}%
    }
    \label{tab:sota_quantitative_comp}
\end{table}

\begin{figure}[t!]
    \centering
    \setlength{\tabcolsep}{1.5pt}
    {
    \scriptsize
    \begin{tabular}{@{} c|cccc @{}}
        
        \includegraphics[width=0.19\textwidth]{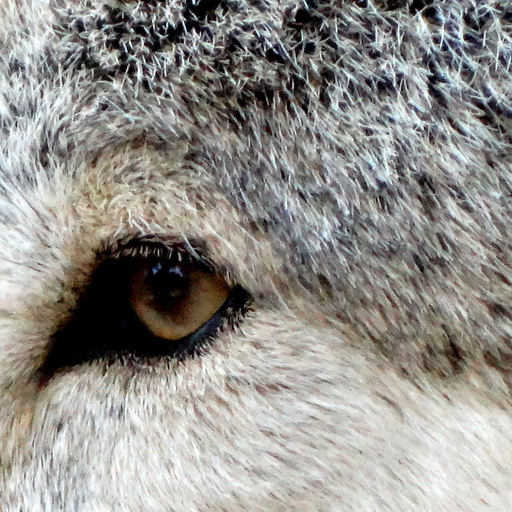} &
        \includegraphics[width=0.19\textwidth]{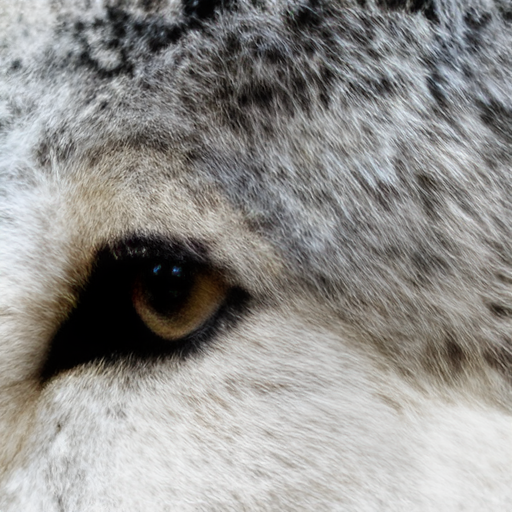} &
        \includegraphics[width=0.19\textwidth]{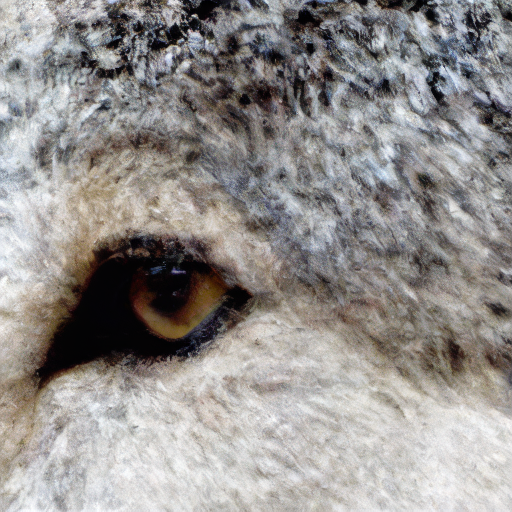} &
        \includegraphics[width=0.19\textwidth]{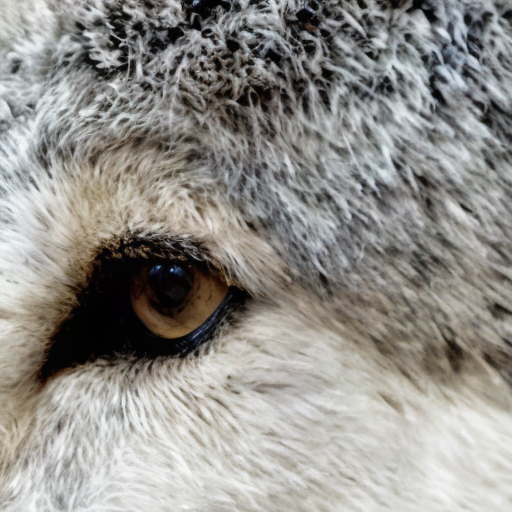} &
        \includegraphics[width=0.19\textwidth]{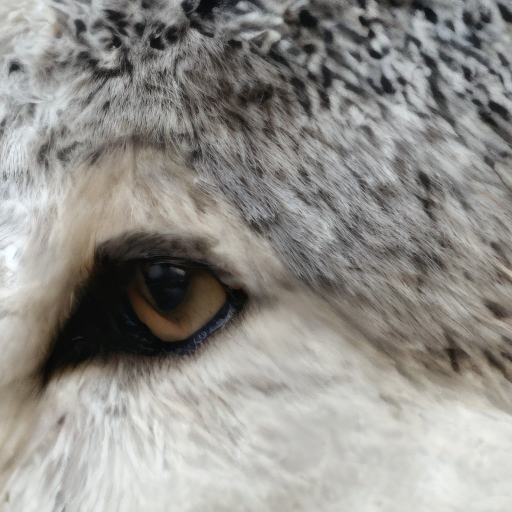} \\

        \includegraphics[width=0.19\textwidth]{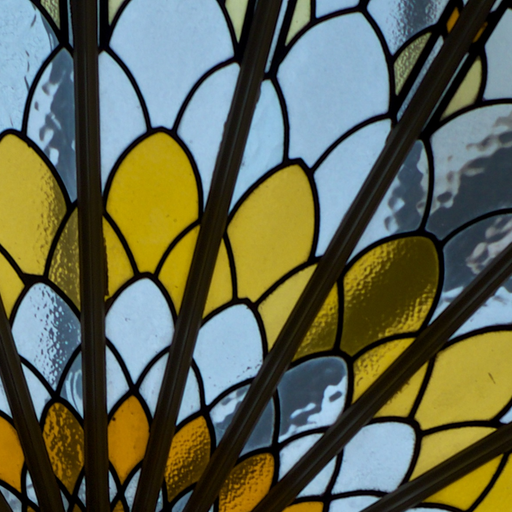} &
        \includegraphics[width=0.19\textwidth]{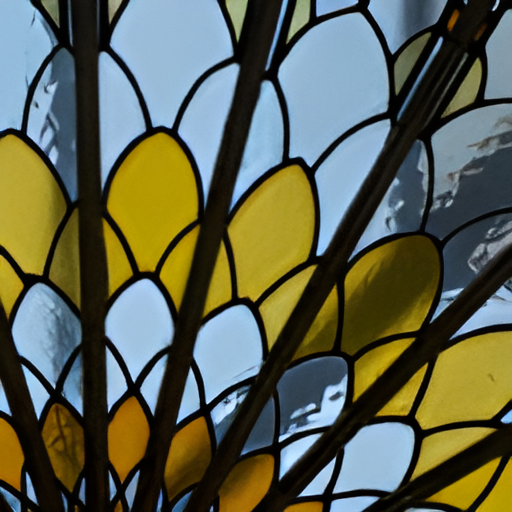} &
        \includegraphics[width=0.19\textwidth]{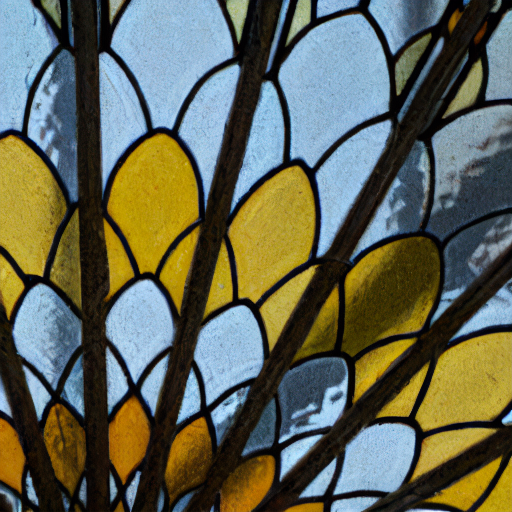} &
        \includegraphics[width=0.19\textwidth]{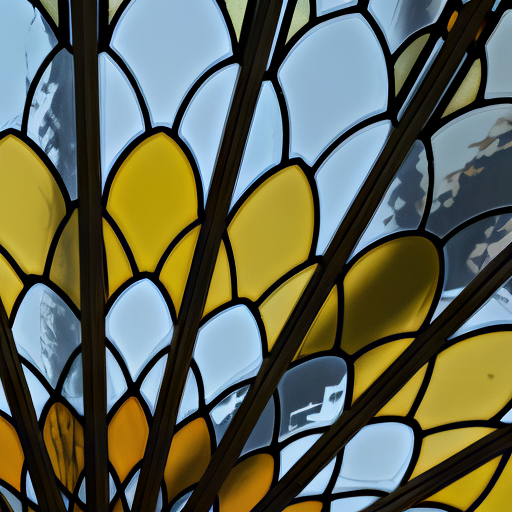} &
        \includegraphics[width=0.19\textwidth]{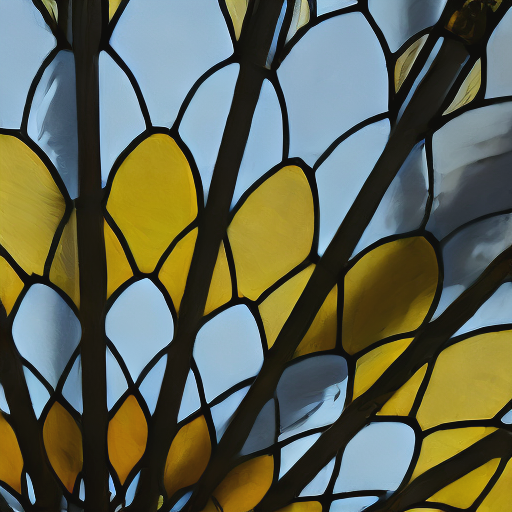} \\

        \includegraphics[width=0.19\textwidth]{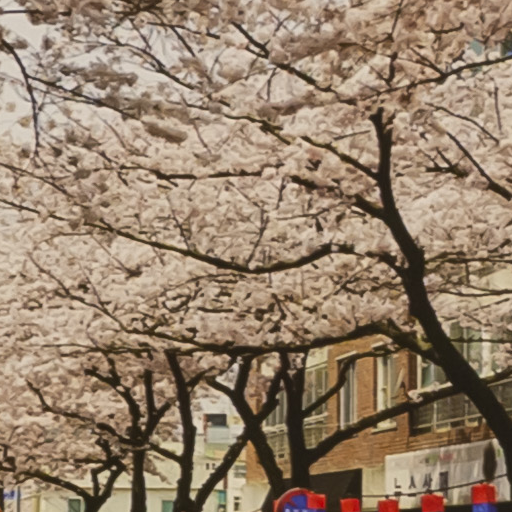} &
        \includegraphics[width=0.19\textwidth]{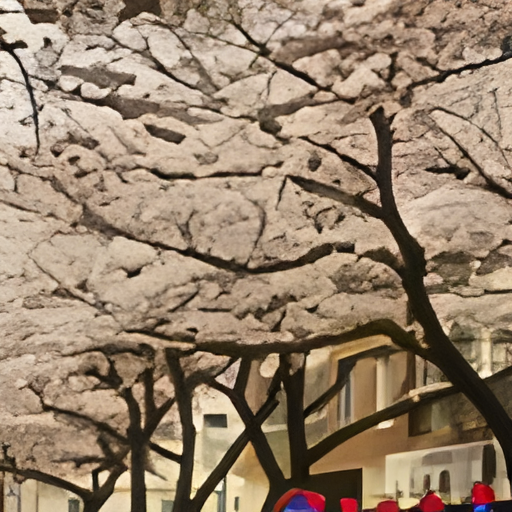} &
        \includegraphics[width=0.19\textwidth]{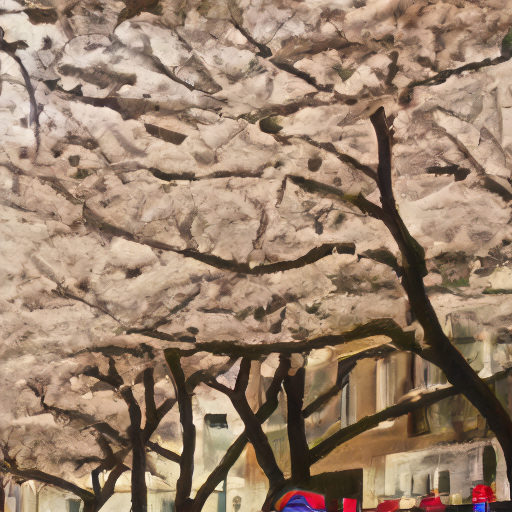} &
        \includegraphics[width=0.19\textwidth]{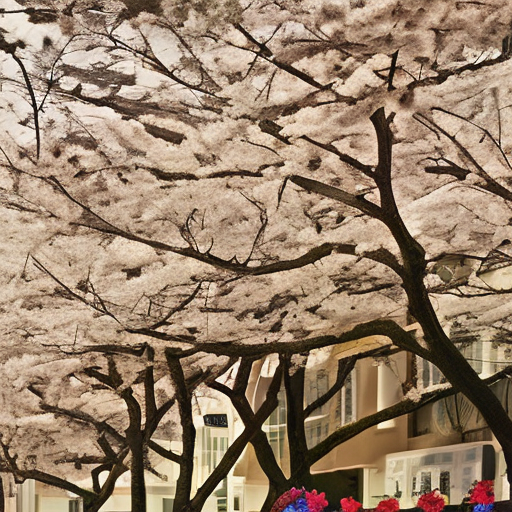} &
        \includegraphics[width=0.19\textwidth]{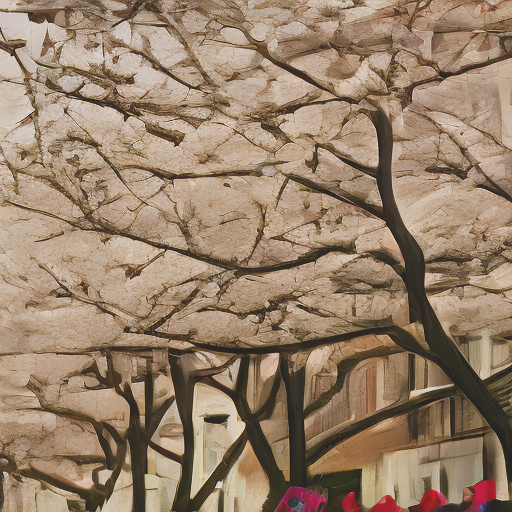} \\

        \includegraphics[width=0.19\textwidth]{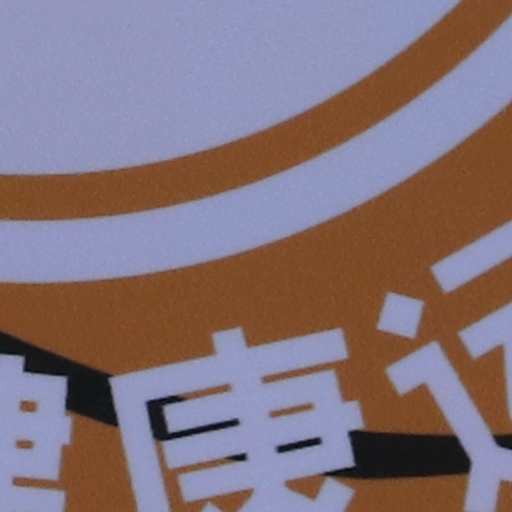} &
        \includegraphics[width=0.19\textwidth]{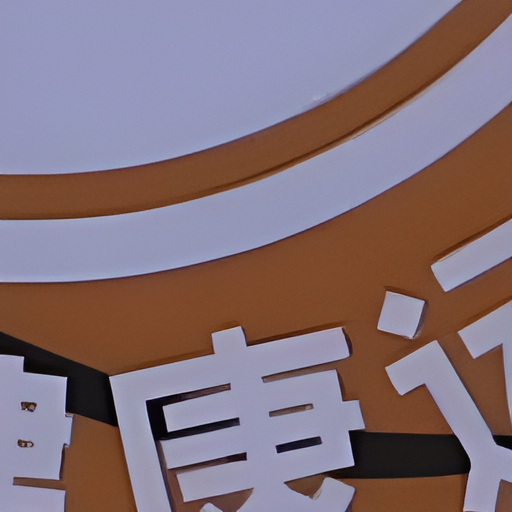} &
        \includegraphics[width=0.19\textwidth]{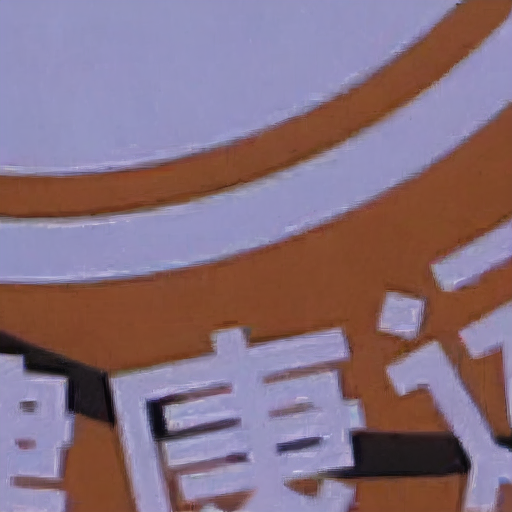} &
        \includegraphics[width=0.19\textwidth]{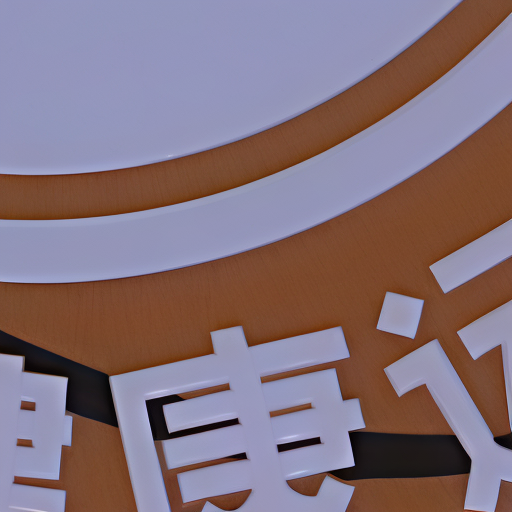} &
        \includegraphics[width=0.19\textwidth]{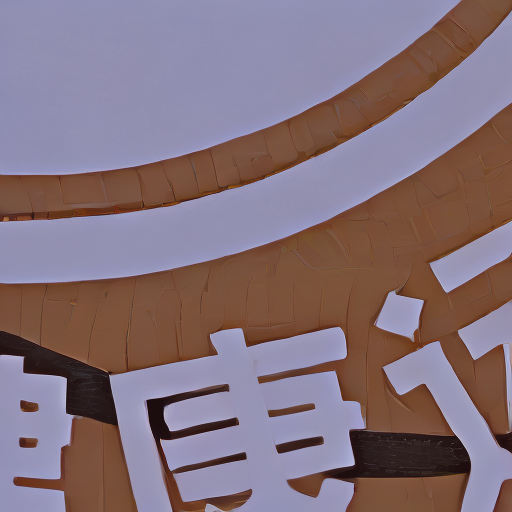} \\

        \includegraphics[width=0.19\textwidth]{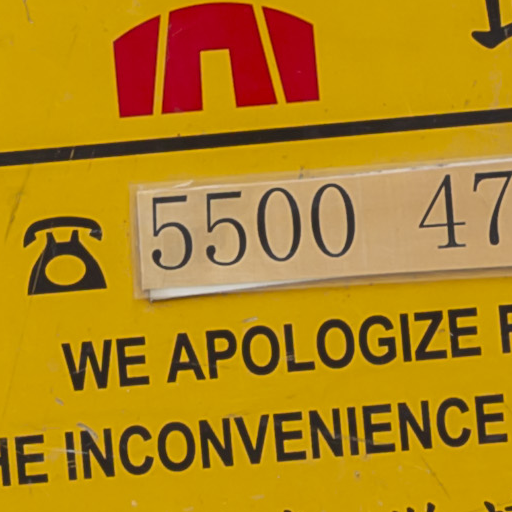} &
        \includegraphics[width=0.19\textwidth]{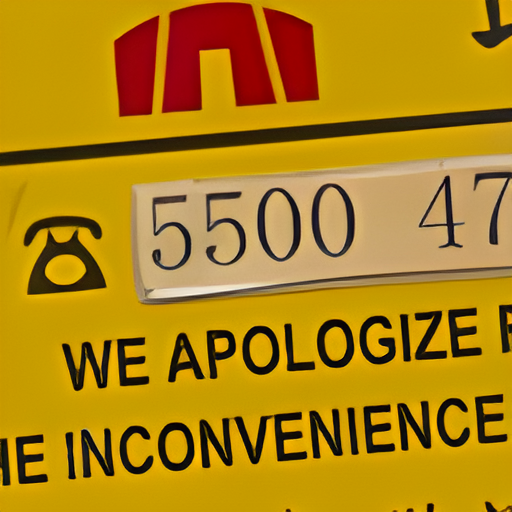} &
        \includegraphics[width=0.19\textwidth]{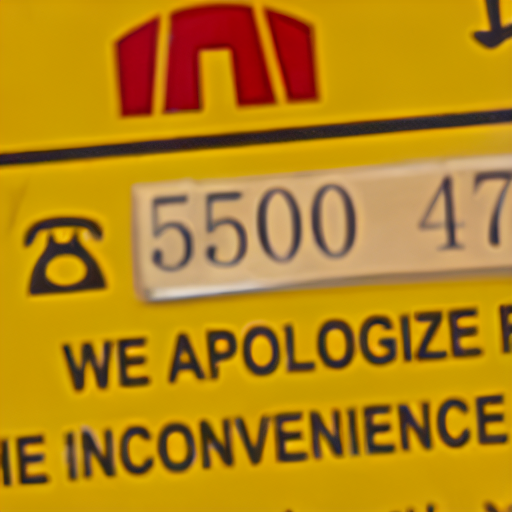} &
        \includegraphics[width=0.19\textwidth]{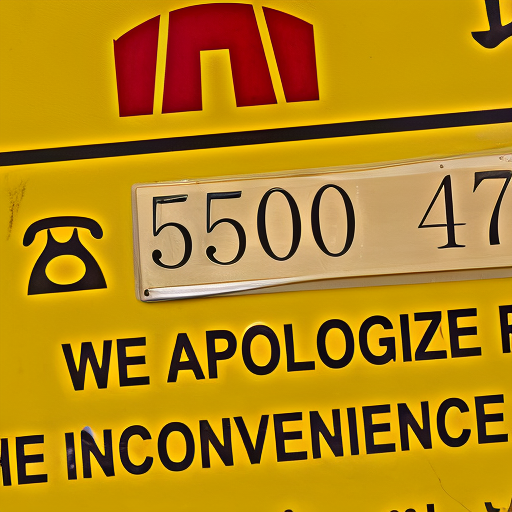} &
        \includegraphics[width=0.19\textwidth]{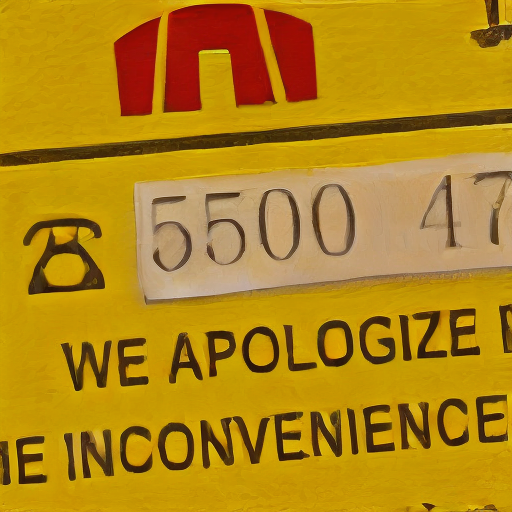} \\[1ex]
        
        GT & 
        Real-ESRGAN & 
        LDM & 
        SeeSR & 
        \textbf{SegESR} \\[0.3ex]
        
        &
        \cite{wang2021real} & 
        \cite{rombach2022high} &
        \cite{wu2024seesr} 
        & \textbf{(ours)}

        \\
        
    \end{tabular}
    }
    \caption{Qualitative comparison on synthetic (top two rows) and real-world (bottom four rows) datasets. Guided by a dense structural scaffold, SegESR synthesizes faithful textures while preventing the geometric hallucinations typical of purely semantic baselines. Best viewed zoomed in.}
    \label{fig:quali_comparison}
\end{figure}

\subsection{Comparison with State-of-the-Art}
\label{sec:comparison_sota}

\textbf{Evaluation on Synthetic Data.} \cref{tab:sota_quantitative_comp} summarizes the quantitative performance of SegESR against related methods. In the controlled setting of DIV2K-Val, our model establishes new highs in pixel-level fidelity. Specifically, we surpass our direct baseline, SeeSR, by $+2.22$ dB in PSNR and $+0.06$ in SSIM. This result validates our core hypothesis: under known degradation conditions, the explicit spatial priors derived from SAM 2 effectively constrain the diffusion process, enforcing accurate geometric reconstructions that semantic-only cues often miss. SegESR also remains competitive on DISTS ($0.2438$) and MUSIQ ($67.35$), ranking second among all compared approaches. For a direct comparison with the closest prior work,~\cite{wang2025enhanced}, our design improves PSNR by $+0.12$ dB, indicating that exposing the diffusion process to fine-grained boundary signals provides measurable additional fidelity. Qualitatively, as shown in \cref{fig:showcase,fig:quali_comparison}, this translates into visible benefits: in complex scenes, Real-ESRGAN, LDM and SeeSR exhibit structural hallucinations or yield excessively smoothed textures, whereas SegESR enforces distinct object separation and preserves boundary integrity.

\textbf{Evaluation on Real-World Data.} On the real-world benchmark, \cref{tab:sota_quantitative_comp}, the evaluation paradigm naturally shifts towards perceptual quality. SegESR achieves the best CLIPIQA score and ranks second on MUSIQ, indicating that human-aligned aesthetic appeal is successfully maintained. In contrast, full-reference fidelity metrics and DISTS weaken on this benchmark, trailing behind GAN-based methods and diffusion baselines. We interpret such trade-off as evidence that the dense structural priors derived from SAM 2 generalize less reliably under heterogeneous real-world degradations: when the segmentation backbone encounters unseen, in-the-wild artifacts, it can produce imperfect or misaligned guidance maps. Visually, real-world scenarios represent a significant challenge for existing frameworks. As shown in \cref{fig:showcase,fig:quali_comparison}, Real-ESRGAN and SeeSR suffer from spurious texture synthesis, generating content that clashes with the semantic context. In addition, LDM yields blurry results, lacking high-frequency definition. Conversely, SegESR improves structural alignment and produces cleaner reconstructions.

\begin{table}[t!]
    \centering
    \caption{Comprehensive quantitative comparison of SegESR variants, fusion strategies, and perceptual losses on DIV2K-Val and RealSR datasets. Missing metrics across different ablation studies are denoted with a dash (-).}
    \resizebox{\textwidth}{!}{%
    \setlength{\tabcolsep}{4pt}
        \begin{tabular}{l|c|ccccc|ccccc}
        \toprule
        \multicolumn{1}{l|}{\rule{0pt}{3ex}\raisebox{-2ex}[0pt][0pt]{\textbf{Method}}} & \raisebox{-2ex}[0pt][0pt]{\textbf{Category}} & \multicolumn{5}{c|}{\textbf{DIV2K-Val}} & \multicolumn{5}{c}{\textbf{RealSR}} \\[1ex] 
        & & PSNR $\uparrow$ & SSIM $\uparrow$ & DISTS $\downarrow$ & MUSIQ $\uparrow$ & CLIPIQA $\uparrow$ & PSNR $\uparrow$ & SSIM $\uparrow$ & DISTS $\downarrow$ & MUSIQ $\uparrow$ & CLIPIQA $\uparrow$ \\[1ex] \midrule
        \rule{0pt}{3ex}Baseline & \multirow{5}{*}{\hfil \raisebox{-2ex}[0pt][0pt]{Model variants}\hfil} & 21.19 & 0.5386 & - & \underline{68.33} & \underline{0.6946} & \textbf{25.18} & \textbf{0.7216} & - & \textit{69.77} & \textit{0.6612} \\[1ex] 
        + V1 & & 22.77 & 0.5718 & - & \textbf{71.07} & \textbf{0.7329} & 23.72 & 0.6774 & - & \textbf{71.16} & \textbf{0.6984} \\[1ex] 
        + V2 & & \textbf{23.61} & \textit{0.6002} & - & \textit{68.30} & \textit{0.6733} & \underline{24.75} & \underline{0.7035} & - & \underline{70.13} & \underline{0.6737} \\[1ex] 
        + V3 & & \textit{23.26} & \underline{0.6006} & - & 61.9953 & 0.5726 & \textit{24.02} & 0.6821 & - & 64.51 & 0.6039 \\[1ex] 
        \textbf{SegESR} & & \underline{23.41} & \textbf{0.6012} & - & 67.3532 & 0.6596 & 24.01 & \textit{0.6837} & - & 68.69 & 0.6695 \\[1ex] \midrule
        \rule{0pt}{3ex}Sum & \multirow{4}{*}{\hfil \raisebox{-2ex}[0pt][0pt]{Fusion strategies}\hfil} & \underline{23.02} & \textbf{0.5893} & - & \underline{69.05} & \textit{0.6930} & \textbf{23.82} & \textbf{0.6932} & - & \underline{70.34} & \textit{0.6810} \\[1ex] 
        Average & & \textbf{23.08} & \underline{0.5803} & - & \textit{68.21} & \underline{0.7120} & \underline{23.72} & \textit{0.6757} & - & \textit{69.08} & \underline{0.6911} \\[1ex] 
        Conv. & & 22.77 & 0.5718 & - & \textbf{71.07} & \textbf{0.7329} & \underline{23.72} & \underline{0.6774} & - & \textbf{71.16} & \textbf{0.6984} \\[1ex] 
        D. Conv. & & \textit{22.86} & \textit{0.5763} & - & 57.24 & 0.5703 & \textit{23.50} & 0.6637 & - & 61.41 & 0.6022 \\[1ex] \midrule
        \rule{0pt}{3ex}+ LPIPS & \multirow{2}{*}{\hfil \raisebox{-0.8ex}[0pt][0pt]{Perceptual losses}\hfil} & \textbf{23.69} & - & \underline{0.2260} & - & \underline{0.6765} & \textbf{24.86} & - & \underline{0.2438} & - & \underline{0.6749} \\[1ex] 
        + SAM 2 & & \underline{23.57} & - & \textbf{0.2253} & - & \textbf{0.6790} & \underline{24.77} & - & \textbf{0.2433} & - & \textbf{0.6796} \\[1ex] \bottomrule
        \end{tabular}%
    }
    \label{tab:combined_ablation}
\end{table}

\subsection{Ablation Study}
\label{sub:ablation_study}

In this section, we conduct extensive ablation experiments analyzing the impact of individual architectural components, fusion strategies, perceptual objectives, training dynamics, and computational efficiency.

\textbf{Component Analysis.} We consider four variants: \textit{V1} replaces the baseline (SeeSR) serial injection with our parallel PAFB (using only TCA and DCA); \textit{V2} adds SICA; \textit{V3} incorporates SMCA; and SegESR represents the full model with the perceptual loss. Comparing the baseline with V1 isolates the effect of the injection strategy, with all other architectural factors held constant. As detailed in \cref{tab:combined_ablation}, transitioning to parallel fusion yields a substantial performance gain on DIV2K-Val, confirming that processing conditioning signals concurrently effectively mitigates information dilution. The addition of SICA further consolidates fidelity and establishes a stable structural foundation. Introducing SMCA and the full SegESR yields a more nuanced pattern: while SSIM reaches its peak, PSNR and perceptual metrics shift modestly in either direction. We attribute this to the perception-distortion trade-off~\cite{blau2018perception}: strictly enforcing predicted boundaries prevents the model from defaulting to smooth averages in uncertain regions, while supporting the distinct object separation visible in \cref{fig:showcase,fig:quali_comparison}. The choice between V2 and full SegESR is therefore a design decision along the Pareto frontier, and we retain both variants in our analysis to make this explicit.

\textbf{Fusion Strategy.} We then assess four mechanisms in \cref{tab:combined_ablation}, to determine the optimal aggregation strategy for the multi-modal PAFB streams: element-wise summation, averaging, single convolution, and double convolution block. Arithmetic operations exhibit rapid initial convergence, but lack the capacity to dynamically modulate feature importance. In fact, treating priors equally suppresses high-variance embeddings in SICA and SMCA, ultimately leading to training instability. Conversely, the double convolution underperforms. The expanded parameter space can lead to overfitting to the noise inherent in the conditioning signals, thereby degrading perceptual metrics and generalization. The single convolution, $\phi_{fuse}$ of \cref{eq:fusion}, emerges as the most robust design. It provides sufficient learnable parameters to adaptively weight the inputs, while remaining compact enough to ensure training stability. For this reason, we decided to adopt it as the default fusion strategy for SegESR.

\begin{figure}[t!]
    \centering
    
    \setlength{\tabcolsep}{1.5pt} 
    {\scriptsize
    \begin{tabular}{@{} cc|cc @{}}
        \includegraphics[width=0.22\textwidth]{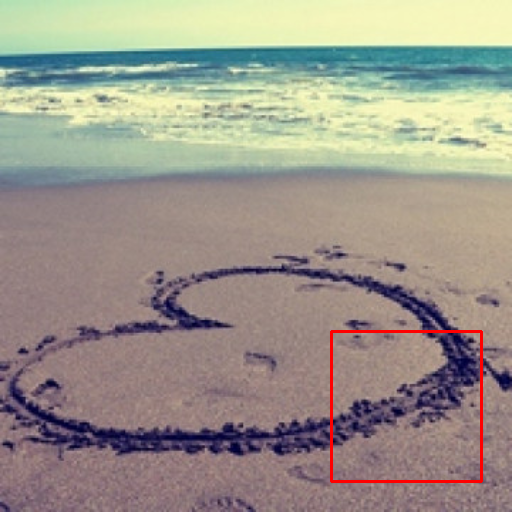} &
        \includegraphics[width=0.22\textwidth]{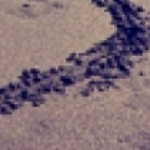} &
        \includegraphics[width=0.22\textwidth]{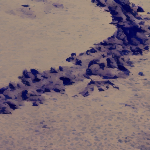} &
        \includegraphics[width=0.22\textwidth]{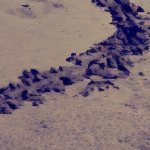} \\[1ex]
        
        GT with ROI & 
        GT &
        SegESR + LPIPS & 
        \textbf{SegESR + SAM 2} \\
    \end{tabular}
    }
    \caption{A qualitative comparison of SegESR on a real image using SAM 2 and LPIPS perceptual losses. Best viewed zoomed in.}
    \label{fig:comp_loss}
    
    \bigskip
    
    \includegraphics[width=\textwidth]{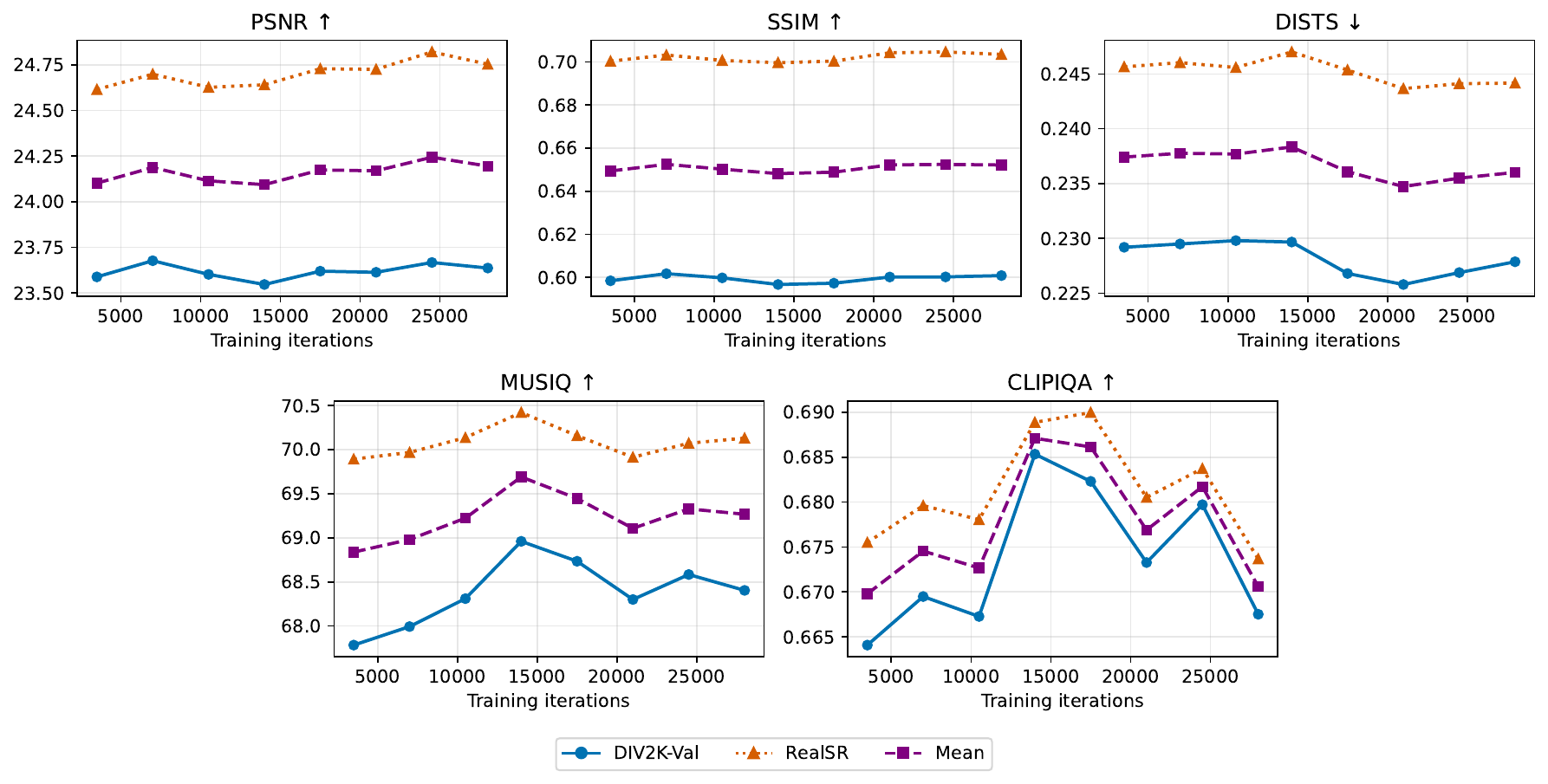}
    \caption{SegESR training dynamics evaluated across representative metrics.}
    \label{fig:train_dynamics}
\end{figure}

\textbf{Loss Function Analysis.} Within the V2 framework, we further validate our novel perceptual objective (\cref{tab:combined_ablation}, \cref{fig:comp_loss}) by comparing the proposed $\mathcal{L}_{sam}$ against a standard penalty ($\mathcal{L}_{lpips}$, $\lambda=0.1$). Relying on spatially-invariant classification features, $\mathcal{L}_{lpips}$ can lead to over-sharpening textures and structural inconsistencies. On the other hand, $\mathcal{L}_{sam}$ provides a geometric anchor. By penalizing discrepancies within the SAM 2 feature manifold, it constrains the diffusion trajectory, ensuring that the recovered details respect object boundaries and global spatial relationships.

\textbf{Training Dynamics.} The temporal evolution across eight intermediate checkpoints for the V2 variant has been analyzed (\cref{fig:train_dynamics}), observing a distinct bi-phasic convergence trajectory. During the initial $14K$ iterations, the model exhibits steep, uniform improvements in the metrics, indicating that SICA's embeddings are rapidly assimilated into the pre-trained diffusion feature space. Subsequently, the network enters a regime of diminishing returns. While PSNR and SSIM stabilize, the other metrics oscillate or marginally degrade. An insightful conclusion can be drawn: to minimize the composite objective, SegESR trades the aggressive texture generation seen mid-training for safer reconstructions. Therefore, the optimal balance emerges earlier in the optimization schedule.

\textbf{Inference Efficiency.} Finally, we investigate efficiency. \cref{tab:vram_time_results} details the computational footprint of the SegESR variants. The baseline requires $\sim 8GB$ of VRAM and $\sim 3.3s$ latency. The parallel stream introduces negligible overhead, while the structural conditioning adds measurable cost: global embeddings increase memory by $\sim 2GB$ and latency by $\sim 1s$; mask processing and the full model scale demands further, peaking at $14.8GB$ for HR inputs. We note that DAPE and SAM 2 are executed once per image prior to the iterative denoising loop, so their cost does not scale with the number of diffusion steps.

\begin{table}[!t]
    \centering
    \scriptsize
    \caption{Performance analysis comparing peak VRAM usage and average per-image inference time on a single NVIDIA RTX 4090.}
    \label{tab:vram_time_results}
    \setlength{\tabcolsep}{4pt} 
    \begin{tabular}{l|cc|cc}
        \toprule
        \multicolumn{1}{l|}{\rule{0pt}{3ex}\raisebox{-2ex}[0pt][0pt]{\textbf{Method}}} & \multicolumn{2}{c|}{\textbf{DIV2K-Val}} & \multicolumn{2}{c}{\textbf{RealSR}} \\[1ex]
        & VRAM (GB) & Time (s/image) & VRAM (GB) & Time (s/image) \\[1ex] \midrule
        
        \rule{0pt}{3ex}Baseline & $7.8$ & $3.317$ & $7.8$ & $3.321$ \\[1ex]
        + V1 & $7.9$ & $3.119$ & $7.9$ & $3.128$ \\[1ex]
        + V2 & $10.0$ & $4.426$ & $10.0$ & $4.397$ \\[1ex]
        + V3 & $12.4$ & $5.492$ & $12.4$ & $5.383$ \\[1ex]
        \textbf{SegESR} & $14.0$ & $5.558$ & $14.0$ & $5.836$ \\[1ex] \bottomrule
    \end{tabular}
\end{table}

\section{Conclusion}
\label{sec:conclusion}

In this work, we addressed the challenge of structural hallucinations in diffusion-based ISR using the robust spatial priors of SAM 2. By introducing PAFB, we implemented a parallel injection mechanism that disentangles the conditioning signals, balancing high-frequency texture synthesis with strict boundary adherence. We established that optimizing within the SAM 2 feature manifold yields gains in geometric fidelity compared to standard perceptual objectives.

Despite its strong performance, explicit structural guidance has its trade-offs. First, under severe degradation, rigid mask priors can override the generative flexibility and lead to warping. Second, the framework heavily relies on the frozen SAM 2 encoder; extreme or out-of-distribution artifacts can mislead the initial mask prediction, propagating geometric errors into the final reconstruction.

Future research will explore adaptive gating to modulate the influence of the mask based on degradation severity. Additionally, developing degradation-aware segmentation backbones could significantly improve robustness. Finally, extending SegESR's parallel fusion to Video Super-Resolution (VSR) represents a promising avenue. We believe that SegESR's strategy of disentangling spatial and semantic priors marks a critical step toward achieving controllable and geometrically consistent super-resolved images.

\bibliographystyle{splncs04}
\bibliography{main}

\clearpage
\appendix
\def\theHsection{appendix.\Alph{section}}
\def\theHsubsection{\theHsection.\arabic{subsection}}
\section{Appendix}
\label{sup:appendix}
\suppressfloats[t]

\subsection{Conditioning Extraction Details}
\label{sup:conditioning}

To ensure the full reproducibility of SegESR, we provide the explicit steps and hyperparameter settings used to extract the conditioning priors. Specifically, we detail the exact inference logic, resolution constraints, and filtering thresholds employed in our implementation.

\begin{figure}[t!]
    \centering
    \includegraphics[width=\textwidth]{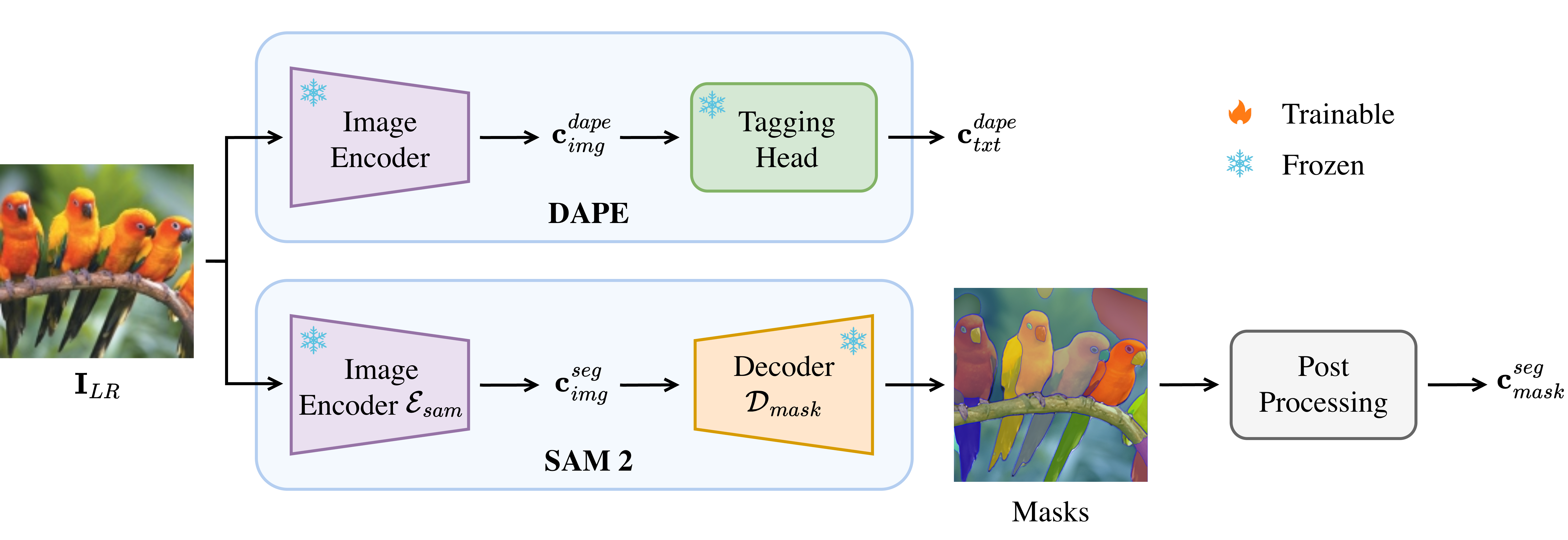}
    \caption{Conditioning extraction pipeline. The semantic stream (top) extracts $\mathbf{c}^{dape}_{img}$ and $\mathbf{c}^{dape}_{txt}$ with DAPE to guide texture synthesis. The structural stream (bottom) utilizes SAM 2 with grid prompting and stability filtering to derive $\mathbf{c}^{seg}_{img}$ and $\mathbf{c}^{seg}_{mask}$, enforcing geometric fidelity.}
    \label{fig:conditioning}
\end{figure}

\textbf{Semantic Stream.} Illustrated in \cref{fig:conditioning}, the semantic stream computes the representations required to guide texture synthesis. As outlined in \cref{alg:semantic_stream}, we first resize and normalize $\mathbf{I}_{LR}$ to match the DAPE input resolution of $384 \times 384$~\cite{wu2024seesr}. Subsequently, the encoder yields high-dimensional embeddings that serve two distinct functions: they are directly retained to form the visual condition $\mathbf{c}^{dape}_{img}$, and simultaneously projected through a tagging head to generate $\mathbf{c}^{dape}_{txt}$.

\textbf{Structural Stream.} \cref{alg:structural_stream} specifies the execution instructions, while \cref{fig:conditioning} depicts the corresponding processing flow. The extraction relies on the following hyperparameters:

\begin{itemize}

\item \textbf{Grid Density ($\mathcal{P}$).} We initialize the prompting grid with a resolution of $16 \times 16$. We found this density sufficient to capture fine-grained boundaries without incurring computational overhead.

\item \textbf{Stability Threshold ($\tau$).} The stability variable $\tau$, introduced in the filtering stage, is strictly set to $0.9$. The high value is crucial to prevent SegESR from anchoring to uncertain or hallucinated segmentation artifacts.

\item \textbf{Candidate Cap ($N$).} We fix the maximum number of logits $N$ at $150$. If the count of valid masks exceeds this cap, we prioritize candidates based on descending mask area, ensuring that dominant structural components are preserved over smaller, fragmented regions.

\end{itemize}

\bigskip

\begin{algorithm}[H]
\caption{Semantic stream}
\label{alg:semantic_stream}

\setstretch{1.15}
\footnotesize

\begin{algorithmic}
\Require $\mathbf{I}_{LR}$: Input LR image
\Require $\mathbf{\Phi}_{DAPE}$: Pre-trained DAPE
\State
\State $S \leftarrow 384$ \AlgComment{DAPE input resolution}
\State $\mathbf{x}_{in} \leftarrow \texttt{resize}(\mathbf{I}_{LR}, (S, S))$
\State $\mathbf{x}_{in} \leftarrow \texttt{normalize}(\mathbf{x}_{in}, \mu, \sigma)$ \AlgComment{Preprocessing}
\State $\mathbf{c}_{img}^{dape} \leftarrow \mathbf{\Phi}_{DAPE}.\texttt{generate\_image\_embeds}(\mathbf{x}_{in})$ \AlgComment{Embedding extraction}
\State \textit{tags} $\leftarrow \mathbf{\Phi}_{DAPE}.\texttt{inference}(\mathbf{x}_{in})$ \AlgComment{Tag extraction}
\State $\mathbf{c}_{txt}^{dape} \leftarrow \texttt{concatenate}(\textit{tags}, \texttt{`,'})$
\State \textbf{return} $\{\mathbf{c}_{txt}^{dape}, \mathbf{c}_{img}^{dape}\}$

\end{algorithmic}
\end{algorithm}

\begin{algorithm}[t!]
\caption{Structural stream}
\label{alg:structural_stream}

\setstretch{1.15}
\footnotesize

\begin{algorithmic}[1]
\Require $\mathbf{I}_{LR}$: input LR image
\Require $\mathcal{E}_{sam},\, \mathcal{D}_{mask}$: SAM\,2 encoder and mask decoder
\Statex
\State $\mathcal{P} \gets 16 \times 16,\quad \tau \gets 0.9,\quad N \gets 150$ \AlgComment{Prompting parameters}
\State $\mathbf{c}^{seg}_{img} \gets \mathcal{E}_{sam}^{(L)}(\mathbf{I}_{LR})$ \AlgComment{Embedding extraction}
\State $\textit{raw\_masks} \gets \mathcal{D}_{mask}(\mathbf{c}^{seg}_{img},\, p) \quad \forall\, p \in \mathcal{P}$ \AlgComment{Mask generation}
\State $\textit{valid\_masks} \gets \texttt{filter}(\textit{raw\_masks},\, \alpha > \tau)$
\State $\textit{top\_masks} \gets \texttt{select}(\textit{valid\_masks},\, N)$ \AlgComment{Filtering \& selection}
\State $\mathbf{L} \gets \texttt{extract\_logits}(\textit{top\_masks})$
\State $\mathbf{c}^{seg}_{mask} \gets \max\bigl(\mathcal{B}(\mathbf{L})\bigr)$ \AlgComment{Upsampling \& aggregation}
\State \Return $\{\mathbf{c}^{seg}_{img},\, \mathbf{c}^{seg}_{mask}\}$
\end{algorithmic}
\end{algorithm}

\subsection{Perception-Distortion Dynamics}
\label{sup:convergence_analysis}

\cref{tab:train_dynamics} offers a granular view of the convergence dynamics for the V2 variant of SegESR, and \cref{tab:train_dynamics_2} extends the analysis to two additional benchmarks (DRealSR and RealLR200~\cite{wu2024seesr}) not reported in the main paper.

\textbf{Perceptual Saturation.} We observe that no-reference metrics (MUSIQ~\cite{ke2021musiq} and CLIPIQA~\cite{wang2023exploring}) consistently peak around mid-training. Across all datasets, the former attains its maximum at the $14K$ mark, while the latter peak at either $14K$ or $17.5K$ with only marginal differences between the two checkpoints. Beyond this point, further training does not translate into improved perceptual quality. Notably, DISTS~\cite{ding2020image} does not exhibit the same plateau and continues to progress until step $21K$.

\textbf{Pixel-level Convergence.} In contrast, PSNR and SSIM increase well beyond the perceptual peak. On benchmarks with available GT, both metrics either reach their optima in the final third of the optimization, between $24.5K$ and $28K$ iterations. Such delayed stabilization delimits a refinement phase: having established texture priors by step $14K$, the model spends the latter part of training reducing structural deviations, effectively trading perceptual sharpness for tighter alignment.

\begin{table}[t!]
    \centering
    \caption{Quantitative results for the V2 variant of SegESR across various checkpoints on DIV2K-Val and RealSR. Optimal convergence is observed before the final training iteration on multiple benchmarks. \textbf{Best}, \underline{second-best}, and \textit{third-best} results are highlighted.}
    \label{tab:train_dynamics}
    \resizebox{\textwidth}{!}{%
    \setlength{\tabcolsep}{3pt}
        \begin{tabular}{c|ccccc|ccccc}
        \toprule
        \multicolumn{1}{c|}{\rule{0pt}{3ex}\raisebox{-2ex}[0pt][0pt]{\textbf{Training Step}}} & \multicolumn{5}{c|}{\textbf{DIV2K-Val}} & \multicolumn{5}{c}{\textbf{RealSR}} \\[1ex]
         & PSNR $\uparrow$ & SSIM $\uparrow$ & DISTS $\downarrow$ & MUSIQ $\uparrow$ & CLIPIQA $\uparrow$ & PSNR $\uparrow$ & SSIM $\uparrow$ & DISTS $\downarrow$ & MUSIQ $\uparrow$ & CLIPIQA $\uparrow$ \\[1ex] \midrule
         
        \rule{0pt}{3ex}3500 & 23.59 & 0.5985 & 0.2292 & 67.78 & 0.6641 & 24.61 & 0.7003 & 0.2456 & 69.89 & 0.6755 \\[1ex]
        7000 & \textbf{23.68} & \textbf{0.6018} & 0.2295 & 67.99 & 0.6695 & 24.70 & 0.7032 & 0.2460 & 69.97 & 0.6796 \\[1ex]
        10500 & 23.60 & 0.5998 & 0.2298 & 68.31 & 0.6673 & 24.63 & 0.7007 & 0.2456 & \textit{70.14} & 0.6780 \\[1ex]
        14000 & 23.54 & 0.5967 & 0.2297 & \textbf{68.96} & \textbf{0.6853} & 24.64 & 0.6996 & 0.2470 & \textbf{70.42} & \underline{0.6889} \\[1ex]
        17500 & 23.62 & 0.5973 & \underline{0.2268} & \underline{68.73} & \underline{0.6823} & \textit{24.73} & 0.7004 & 0.2454 & \underline{70.16} & \textbf{0.6899} \\[1ex]
        21000 & 23.61 & 0.6002 & \textbf{0.2258} & 68.30 & 0.6733 & 24.72 & \underline{0.7042} & \textbf{0.2437} & 69.91 & 0.6805 \\[1ex]
        24500 & \underline{23.67} & \textit{0.6003} & \textit{0.2269} & \textit{68.58} & \textit{0.6797} & \textbf{24.82} & \textbf{0.7046} & \underline{0.2441} & 70.07 & \textit{0.6837} \\[1ex]
        28000 & \textit{23.64} & \underline{0.6009} & 0.2279 & 68.40 & 0.6675 & \underline{24.75} & \textit{0.7035} & \textit{0.2442} & 70.13 & 0.6737 \\[1ex] \bottomrule
        \end{tabular}%
    }
\end{table}

\bigskip

\begin{table}[t!]
    \centering
    \caption{Quantitative results for the V2 variant of SegESR across various checkpoints on DRealSR and RealLR200.}
    \label{tab:train_dynamics_2}
    \resizebox{\textwidth}{!}{%
    \setlength{\tabcolsep}{3pt}
        \begin{tabular}{c|ccccc|cc}
        \toprule
        \multicolumn{1}{c|}{\rule{0pt}{3ex}\raisebox{-2ex}[0pt][0pt]{\textbf{Training Step}}} & \multicolumn{5}{c|}{\textbf{DRealSR}} & \multicolumn{2}{c}{\textbf{RealLR200}} \\[1ex] 
        & PSNR $\uparrow$ & SSIM $\uparrow$ & DISTS $\downarrow$ & MUSIQ $\uparrow$ & CLIPIQA $\uparrow$ & MUSIQ $\uparrow$ & CLIPIQA $\uparrow$ \\[1ex] \midrule
        
        \rule{0pt}{3ex}3500 & 27.63 & 0.7571 & 0.2603 & 66.04 & 0.6924 & 67.48 & 0.6472 \\[1ex]
        7000 & \textit{27.74} & 0.7615 & 0.2606 & 66.14 & \textit{0.7001} & 67.61 & 0.6482 \\[1ex]
        10500 & 27.65 & 0.7587 & 0.2607 & \underline{66.42} & 0.6947 & 68.11 & 0.6499 \\[1ex]
        14000 & 27.64 & 0.7569 & 0.2619 & \textbf{66.73} & \underline{0.7040} & \textbf{68.78} & \textbf{0.6693} \\[1ex]
        17500 & \textit{27.74} & 0.7587 & 0.2597 & \textit{66.40} & \textbf{0.7043} & \underline{68.60} & \underline{0.6630} \\[1ex]
        21000 & \underline{27.75} & \textit{0.7620} & \textbf{0.2573} & 66.21 & 0.6994 & 68.34 & 0.6588 \\[1ex]
        24500 & \textbf{27.81} & \underline{0.7628} & \textit{0.2589} & \underline{66.42} & 0.6990 & \textit{0.6845} & \textit{0.6612} \\[1ex]
        28000 & \textbf{27.81} & \textbf{0.7642} & \underline{0.2585} & 66.36 & 0.6913 & 68.41 & 0.6543 \\[1ex] \bottomrule
        \end{tabular}%
    }
\end{table}

\subsection{Quantitative Comparison on Additional Benchmarks}

\cref{tab:sota_quantitative_comp_drealsr} broadens the cross-method comparison from the main paper to DRealSR and RealLR200. On the no-reference perceptual metrics, SegESR is competitive among the diffusion family: it achieves the second-best MUSIQ on DRealSR and third-best on RealLR200, with CLIPIQA scores in a comparable range. Regarding full-reference metrics, the model remains alongside the other diffusion architectures but trails the GAN-based baselines.

\begin{table}[t!]
    \centering
    \caption{Quantitative comparison between our model SegESR and state-of-the-art GAN~\cite{wang2021real,zhang2021designing} and diffusion-based~\cite{rombach2022high,wang2024exploiting,yue2023resshift,lin2024diffbir,yang2024pixel,wu2024seesr} ISR methods (divided by architecture) across DRealSR and RealLR200. Missing values (-) denote metrics not reported in the corresponding papers.}
    \resizebox{\textwidth}{!}{%
    \setlength{\tabcolsep}{3pt}
        \begin{tabular}{l|c|ccccc|cc}
        \toprule
        \multicolumn{1}{l|}{\rule{0pt}{3ex}\raisebox{-2ex}[0pt][0pt]{\textbf{Method}}} & \raisebox{-2ex}[0pt][0pt]{\textbf{Architecture}} & \multicolumn{5}{c|}{\textbf{DRealSR}} & \multicolumn{2}{c}{\textbf{RealLR200}} \\[1ex] 
        & & PSNR $\uparrow$ & SSIM $\uparrow$ & DISTS $\downarrow$ & MUSIQ $\uparrow$ & CLIPIQA $\uparrow$ & MUSIQ $\uparrow$ & CLIPIQA $\uparrow$ \\[1ex] \midrule
        
        \rule{0pt}{3ex}BSRGAN\mbox{~\cite{zhang2021designing}} & \multirow{2}{*}{\hfil \raisebox{-0.8ex}[0pt][0pt]{GAN-based}\hfil} & \textbf{28.75} & \underline{0.8031} & \underline{0.2142} & 57.14 & 0.4915 & 64.87 & 0.5679 \\[1ex] 
        Real-ESRGAN\mbox{~\cite{wang2021real}} & & \underline{28.64} & \textbf{0.8053} & \textbf{0.2089} & 54.18 & 0.4422 & 62.94 & 0.5389 \\[1ex] \midrule
        
        \rule{0pt}{3ex}LDM\mbox{~\cite{rombach2022high}} & \multirow{7}{*}{\hfil \raisebox{-3ex}[0pt][0pt]{Diffusion-based}\hfil} & 27.98 & 0.7453 & \textit{0.2259} & 53.73 & 0.5706 & - & - \\[1ex] 
        StableSR\mbox{~\cite{wang2024exploiting}} & & 28.13 & 0.7542 & 0.2263 & 58.42 & 0.6206 & 63.30 & 0.6068 \\[1ex]
        ResShift\mbox{~\cite{yue2023resshift}} & & \textit{28.46} & 0.7673 & 0.2656 & 50.60 & 0.5342 & 60.18 & 0.6486 \\[1ex] 
        DiffBIR\mbox{~\cite{lin2024diffbir}} & & 26.76 & 0.6576 & 0.2749 & 61.19 & 0.6346 & 62.06 & \textit{0.6509} \\[1ex] 
        PASD\mbox{~\cite{yang2024pixel}} & & 27.00 & 0.7084 & 0.2515 & \textit{64.81} & \underline{0.6773} & \underline{68.20} & \underline{0.6797} \\[1ex]
        SeeSR\mbox{~\cite{wu2024seesr}} & & 28.17 & \textit{0.7691} & 0.2315 & \textbf{64.93} & \textbf{0.6804} & \textbf{69.71} & \textbf{0.6813} \\[1ex]
        \textbf{SegESR (ours)} & & 27.34 & 0.7641 & 0.2747 & \underline{64.86} & \textit{0.6484} & \textit{67.33} & 0.6445 \\[1ex] \bottomrule
        \end{tabular}%
    }
    \label{tab:sota_quantitative_comp_drealsr}
\end{table}

\end{document}